\documentclass[final,1p,times]{elsarticle}
\usepackage{etoolbox}
\patchcmd{\subsubsection}{\itshape}{\bfseries}{}{}
\patchcmd{\subsection}{\itshape}{\bfseries}{}{}

\usepackage{amssymb}
\usepackage{amsmath}
\usepackage{amsthm}
\usepackage{booktabs}
\usepackage{bm}
\usepackage{graphicx}
\usepackage{tabularx}
\usepackage{makecell}
\usepackage{placeins}

\theoremstyle{remark}

\journal{Computer Methods in Applied Mechanics and Engineering}

\begin{document}

\begin{frontmatter}

\title{The A4--Park Neural Operator with Geometry as an Input}

\author[1]{Wenpu Du}
\author[1]{Wenzheng Xu\corref{cor1}}
\ead{xuwznuc@163.com}

\cortext[cor1]{Corresponding author}

\affiliation[1]{organization={School of Environment and Safety Engineering, North University of China},
	city={Taiyuan},
	postcode={030051},
	country={China}}

\begin{abstract}
Neural operators learn reusable field-to-field maps for PDEs, but most still learn geometry, material symmetry, and wave physics from data. Changing the equation or material needs retraining, parameters grow with problem size, and extrapolation is limited by data coverage. A central question is how to encode physical symmetry into the operator so one readout can be reused. This paper proposes the A4--Park neural operator, which combines a four-axis tetrahedral encoding, four A4 generators spanning linear equivariant kernels, a Park frame with operator co-rotation transform (OCRT), and task geometry as an input. A unified slot readout is fitted per task in closed form. A4 equivariance compresses a 36-dimensional kernel to 4 dimensions; deviatoric channels form a tight frame; common rotation is equivariant to machine precision. At the same parameter budget, its iterative branch outperforms FNO and DeepONet on cubic elasticity, loading history, and 1D/2D waves. With published elastic constants, it predicts plane-strain waves in W, Al, Si, Ni, and Cu crystals. Per-crystal readout fitting beats random and dense kernels in one-step and long-time errors. Exchanging the W and Cu propagation operators raises the error by more than ten orders of magnitude after refitting. It distills Clarke projection, Fortescue decomposition, and the Park transform from three-phase electrical engineering into a transferable algebra, with applications from electric machines to multiphase systems and material waves. A4--Park shows symmetry can be written as kernel algebra, not only learned from data, and points toward next-generation interpretable, low-parameter, physics-symmetric neural operators.
\end{abstract}

\begin{keyword}
neural operator \sep operator learning \sep A4 symmetry \sep Park frame \sep OCRT \sep geometry input \sep long-horizon prediction
\end{keyword}

\end{frontmatter}

\section{Introduction}
\label{sec:intro}

What parts of a wavefield prediction model can be kept when moving from a tungsten single crystal to a copper single crystal? Both materials have the same cubic symmetry, so the same form of tensor coupling is allowed. Their elastic constants, however, produce different wave propagation. If an operator can separate these two kinds of information, material symmetry can define a kernel structure shared across materials, while the elastic constants can directly set the propagation for each material.

Finite element, finite difference, and finite volume methods give reliable numerical solutions for fluid, solid, heat transfer, and wave problems. When a parameter or an input field changes, the problem often has to be solved again. A neural operator turns a class of problems into a map between function spaces \cite{ref3}. It learns the solution operator from paired input and output fields, and then predicts the field for a new input.

How well a solution operator can be represented depends on how field information is organized. DeepONet encodes the input function and the output location separately, and then combines them through an inner product \cite{ref2}. The Fourier neural operator (FNO) learns convolution kernels in the frequency domain \cite{ref1}. The wavelet neural operator \cite{ref4} and the multiwavelet operator \cite{ref6} use local bases to resolve space and frequency at the same time. U-FNO \cite{ref8} and U-NO \cite{ref9} add multiscale U-shaped structures, GNOT uses a Transformer for irregular grids \cite{ref10}, and Geo-FNO maps complex geometry to a regular computational domain \cite{ref7}. Adaptive Fourier operators have also been used for large-scale weather prediction and multiscale modeling \cite{ref13,ref14}. Systematic comparisons show that error differences between models come from the network, the data, and the evaluation protocol \cite{ref5}.

Physical knowledge can also be incorporated into the learning process. The universal approximation theory of neural networks \cite{ref40} provides a basis for function representation. Physics-informed methods put equation residuals into the loss \cite{ref36,ref37,ref38}, and sparse identification extracts governing equations from data \cite{ref39}. In operator learning, equation constraints have been used to train solution operators \cite{ref11}, and a variational DeepONet has been used to predict crack paths in quasi-brittle materials \cite{ref12}. For material mechanics, the known information also includes which tensor components may couple to each other, and along which directions a disturbance propagates. This information can constrain the kernel degrees of freedom a priori, and it can fix what the kernel acts on.

Group-equivariant networks provide tools for constraining tensor coupling. Group convolutions and cubic-symmetry networks bring discrete symmetry into convolution layers \cite{ref15,ref16}. 3D steerable convolutions \cite{ref17}, SE(3)-equivariant attention \cite{ref18}, E(n)-equivariant graph networks \cite{ref19}, E(3)-equivariant potentials \cite{ref20}, tensor field networks \cite{ref21}, Cormorant \cite{ref22}, and geometric message passing \cite{ref23} further develop rotation-equivariant representations for fields and particles. In operator learning, G-FNO has brought group-equivariant convolution into Fourier layers \cite{ref42}. For material response prediction, one cross-task representation problem remains. Different equations have different propagation laws, but material symmetry can impose the same constraint on the tensor kernels in those equations. How to write this constraint directly into the kernel, and how to let different propagation laws share one readout form, is the key to a unified operator.

Cubic crystals provide a natural geometric framework for this construction. Rotating the cubic lattice by 120 degrees about any body diagonal maps the lattice onto itself. Choosing directions along the four body diagonals gives the four vertex directions of a regular tetrahedron. Their even permutations form the A4 group, which has 12 elements \cite{ref24,ref25}. This directional decomposition is closely related to the microplane concept of representing tensors through directional components \cite{ref34,ref35}. The four-axis encoding organizes normal and in-plane components face by face, and gives a 12-channel tight frame on the deviatoric space \cite{ref26,ref27,ref28,ref29}. On the six-dimensional space of symmetric tensors, A4 equivariance reduces the 36 free coefficients of a general linear kernel to exactly 4.

Three-phase electrical theory offers an algebraic way to organize these directional components and to handle rotating frames. Clarke projection represents a balanced three-phase quantity by two orthogonal components \cite{ref32}. Fortescue sequence decomposition splits a three-phase quantity into positive, negative, and zero sequences \cite{ref31}. The Park transform moves a quantity from a stationary frame to a rotating frame \cite{ref30}. An engineering treatment of symmetrical components is given in \cite{ref33}. On each face of the tetrahedron, the three in-plane projections sum to zero, so two orthogonal components are enough. When the material frame rotates with the field, the Park frame and OCRT let the same material-frame kernel serve different laboratory frames.

The resulting A4--Park neural operator places symmetry, geometry, and the coefficients to be identified in the kernel, the input, and the readout, respectively. The four A4 generators set the allowed tensor coupling. The analysis basis $E$, the difference or integral operator $D$, and the propagation operator $A$ are given by the task. Each task uses the same 72-slot readout, and the coefficients are fitted independently by closed-form least squares. In this way, the physical difference caused by a task change and the change in readout coefficients can be tested separately.

Two comparisons test the role of the kernel basis and the geometry input. In a two-dimensional wave task, the geometry and parameter budget are fixed, and only the A4 generators are replaced by a random basis; the long-time prediction error grows sharply. In the single-crystal application, the kernel basis and readout form are fixed, and only the propagation operators of tungsten and copper are exchanged; even after all slots are refitted, the error relative to the generating spectral solution is more than ten orders of magnitude higher than when the material matches.

The main contributions are as follows.
\begin{itemize}
	\item \textbf{Unified representation.} The four-axis tetrahedral encoding, the A4 generators, the Park frame, and OCRT form a fixed structure. Cubic elasticity, loading history, uniform waves, and layered waves use the same readout form; layered coupling is represented by additional layer harmonics.
	\item \textbf{Algebra and approximation.} The complete basis of A4-equivariant kernels, the deviatoric tight frame, and the equivariance relation under common rotation are given. The representation error of a fixed readout on the restricted class is described by a projection residual.
	\item \textbf{Comparable numerical evidence.} At the same parameter budget, the iterative training branch of A4--Park (seq) is compared with FNO and DeepONet. Two controls with the same geometry, a random kernel (random) and a dense kernel (dense), test the choice of kernel basis and the allocation of parameters.
	\item \textbf{Applicability conditions.} Comparisons over material symmetry classes, orientation information, and interface coupling show when the structural constraint helps.
	\item \textbf{Single-crystal application.} Published elastic constants are fed into the same architecture. Readout coefficients are identified separately for W, Al, Si, Ni, and Cu, and one-step and long-time wavefield predictions are studied over a range of anisotropy strengths.
\end{itemize}

Section~\ref{sec:problem} defines the problem and the baselines. Section~\ref{sec:op} presents the operator construction and the projection-residual criterion. Section~\ref{sec:exp} reports the benchmarks, ablations, and long-horizon rollout results. Section~\ref{sec:app} studies wave propagation in five cubic single crystals. Section~\ref{sec:disc} discusses the limits of applicability and the link to three-phase electrical theory. Section~\ref{sec:concl} summarizes the main conclusions.

\section{Problem and Baselines}
\label{sec:problem}

\subsection{Operator Learning}
\label{sec:problem_op}

Let $a(x)$ and $u(x)$ be the input and output fields. An operator $G$ maps the input function space to the output function space:
\begin{equation}
	u=G(a).
	\label{eq:operator}
\end{equation}
Given training pairs $(a_i,u_i)$, a parameterized operator $G_\theta$ is learned to approximate $G$ on unseen inputs. The prediction error is measured by the relative $L_2$ norm:
\begin{equation}
	\mathrm{err}=\frac{\lVert G_\theta(a)-G(a)\rVert_2}{\lVert G(a)\rVert_2}.
	\label{eq:err}
\end{equation}
A relative error reported as a percentage is $\mathrm{err}\times100\%$. Training and test sets are split by sample, and random seeds are fixed by the comparison protocol.

\subsection{FNO and DeepONet}
\label{sec:problem_baselines}

The FNO baseline uses real-valued Fourier features. The input is transformed to the frequency domain, and the cosine and sine features of 10 low-frequency wavevectors are kept, giving 20 channels. Two constant channels are added, so there are 22 real features. A real $6\times6$ matrix is learned for each feature, and the result is transformed back to physical space. Including the input and output mixing matrices, the model has $22\times36+36+36=864$ learnable real parameters. This count corresponds to the 22 real features and is kept separate from an implementation with 22 complex modes.

DeepONet uses a branch network to encode the input function and a trunk network to encode the output location. Their inner product gives the prediction. The configuration used here has 864 learnable parameters; the breakdown is given in Table~\ref{tab:A1}. Both baselines learn material response and wave propagation from data.

\subsection{Symmetry and Evaluation Protocol}
\label{sec:problem_protocol}

The cubic elastic tensor is invariant under the A4 group. When a symmetric second-order tensor is written as a six-dimensional Mandel vector, the group action is a $6\times6$ permutation-type matrix. Linear kernels that commute with all of these matrices form a four-dimensional space. A basis is given in Section~\ref{sec:op_generators}.

Numerical comparisons are divided into two groups. \textbf{Same-budget comparison} denotes the iterative training branch of A4--Park as seq. seq, FNO, and DeepONet each have 864 learnable parameters and use the same number of training steps and the same loss. \textbf{Unified-readout comparison} fits 72 slots per task in closed form; layered tasks add 8 layer harmonics, for 80 parameters. Same-geometry controls keep the same total number of learnable parameters but change the kernel basis or the parameter allocation. Seeds and grid arrangements for each group are given in Section~\ref{sec:exp_setup}.

\section{The Four-Axis A4--Park Operator}
\label{sec:op}

\begin{figure}[!htbp]
	\centering
	\includegraphics[width=\linewidth]{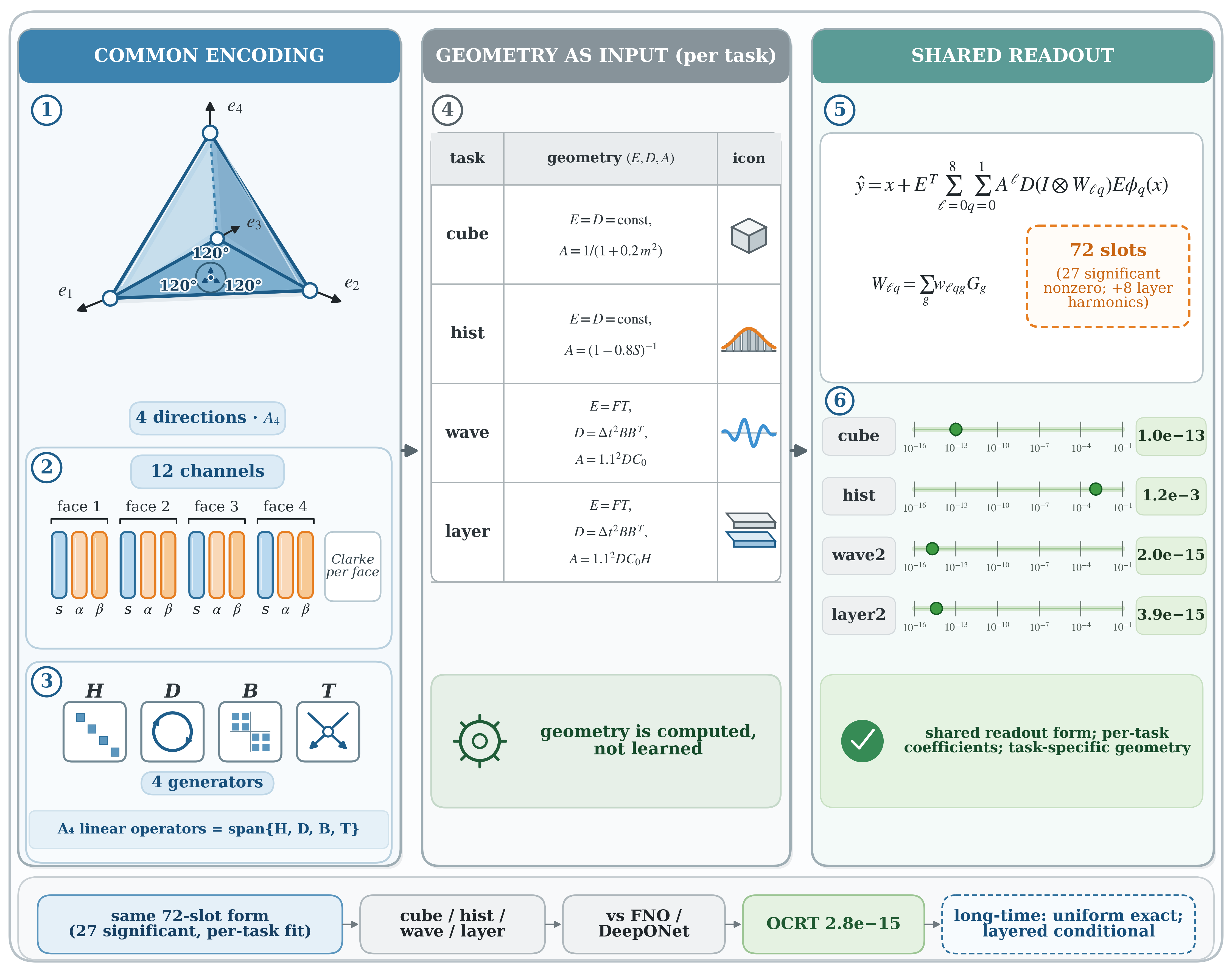}
	\caption{Unified A4--Park architecture. Left: fixed cross-task components---four-axis tetrahedral encoding (four directions, A4 group), 12 channels ($s$, $\alpha$, $\beta$ per face), and four A4 generators $H$, $D$, $B$, $T$. Middle: task-specific geometry input $E$, $D$, $A$ for cube, hist, wave, and layer. Right: shared 72-slot readout and error bars for four tasks. Bottom: same slot form, comparison with FNO/DeepONet, OCRT common-rotation residual ($2.8\times10^{-15}$), and long-time behavior (uniform exact; layered conditional).}
	\label{fig:1}
\end{figure}

\begin{figure}[!htbp]
	\centering
	\includegraphics[width=\linewidth]{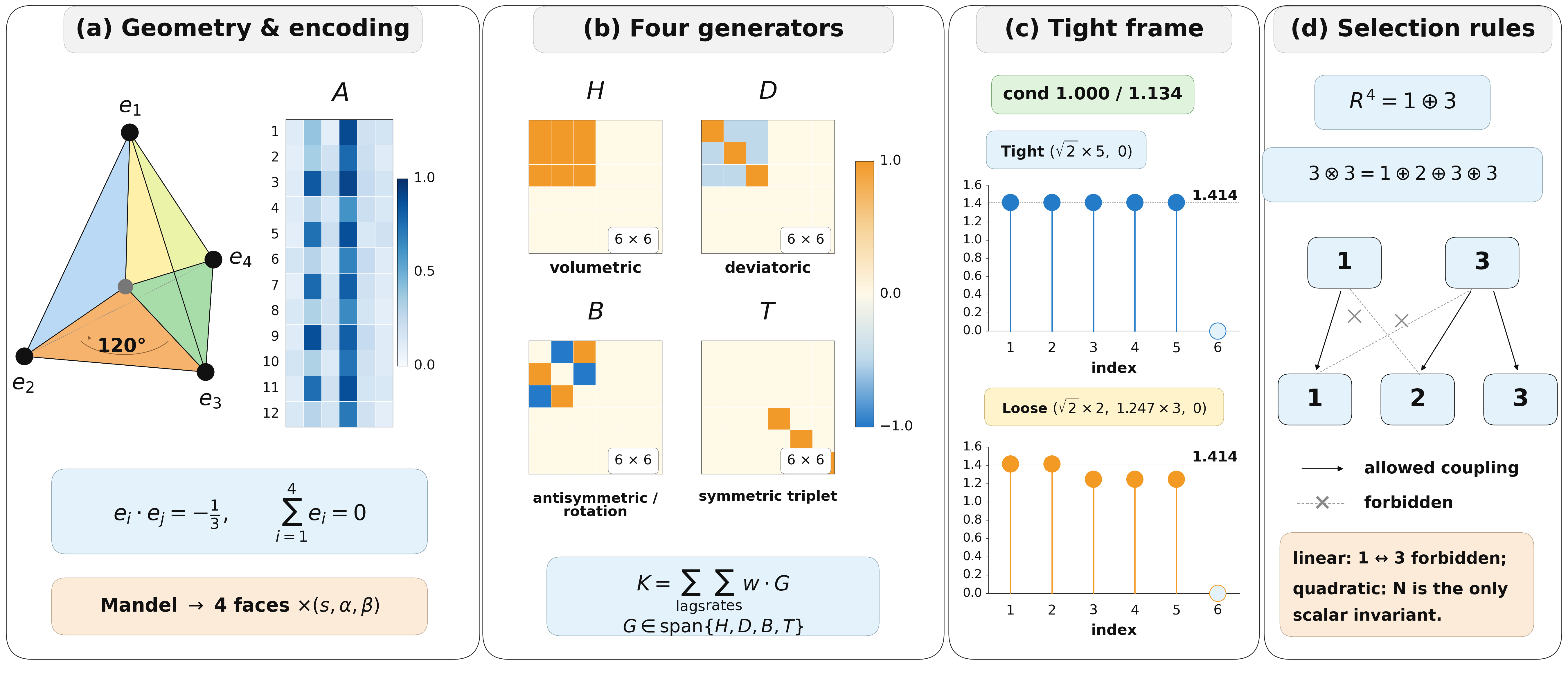}
	\caption{A4 kernel algebra. (a) Tetrahedron and $12\times6$ encoding matrix $A$. (b) Four $6\times6$ generators: $H$ (volumetric), $D$ (deviatoric), $B$ (antisymmetric/rotation), $T$ (symmetric triplet). (c) Nonzero singular values of the tight and loose frames ($\sqrt{2}\times5$, 0 and $\sqrt{2}\times2$, 1.247$\times$3, 0) and nonzero-subspace condition numbers 1.000/1.134. (d) Selection rules $\mathbb{R}^4=\mathbf{1}\oplus\mathbf{3}$ and $\mathbf{3}\otimes\mathbf{3}=\mathbf{1}\oplus\mathbf{2}\oplus\mathbf{3}\oplus\mathbf{3}$; the linear $\mathbf{1}\leftrightarrow\mathbf{3}$ coupling is forbidden, and only one scalar invariant $N$ appears at quadratic order.}
	\label{fig:2}
\end{figure}

Figure~\ref{fig:1} shows the computation from the input field to the output field. Figure~\ref{fig:2} shows the algebraic structure of the A4-equivariant kernel and the coupling selection rules.

\subsection{Structure Overview}
\label{sec:op_structure}

The degrees of freedom of the A4--Park neural operator are partitioned a priori according to the underlying physical structure. The four-axis encoding fixes the tensor representation. The A4 generators constrain the kernel to a restricted space of admissible linear mappings. The Park frame and OCRT convert coordinates between the material frame and the laboratory frame and conjugate the kernel. These three parts are fixed across tasks. For a given task, the geometry input is computed from the equation, the grid, the material, and the layer structure. The readout coefficients are therefore the only task-specific quantities to be identified.

\begin{table}[!htbp]
	\centering
	\caption{Components of the A4--Park neural operator.}
	\label{tab:components}
	\footnotesize
	\setlength{\tabcolsep}{4pt}
	\resizebox{\textwidth}{!}{
	\begin{tabular}{@{}>{\raggedright\arraybackslash}p{0.18\textwidth}>{\raggedright\arraybackslash}p{0.30\textwidth}>{\raggedright\arraybackslash}p{0.20\textwidth}>{\raggedright\arraybackslash}p{0.28\textwidth}@{}}
		\toprule
		Component & Role & Determination & Size \\
		\midrule
		Four-axis encoding & Builds a 12-channel tight frame on the deviatoric space & Fixed & $12\times6$, rank 5, condition number 1 on the nonzero subspace \\
		\addlinespace
		A4 generators & Span the linear equivariant kernel space with $H,D,B,T$ & Fixed & $4\times36$ \\
		\addlinespace
		Park frame and OCRT & Convert coordinates and conjugate the kernel & Fixed transformation rule & $3\times3$; $R_6$: $6\times6$ \\
		\addlinespace
		Geometry input & Analysis basis $E$, difference or integral operator $D$, propagation operator $A$ & Computed per task & --- \\
		\addlinespace
		Unified readout & Determines the kernel $W_{\ell q}$ from coefficients $w_{\ell qg}$ & Closed-form fit per task & $9\times2\times4=72$ slots \\
		\bottomrule
	\end{tabular}}

\end{table}

In this representation, changing the material changes the propagation operator first, while changing the task can also change the analysis basis and the difference or integral operator. The resulting features enter the design matrix in a fixed order, and the readout coefficients are found by one least-squares fit. What is shared across tasks is the encoding rule, the generators, and the organization of the slots.

\subsection{The Tetrahedron and the 12 Channels}
\label{sec:op_tetra}

The four-axis encoding represents the deviatoric part of a symmetric tensor as a set of directional components arranged face by face. The volumetric part is given separately by the trace. Take the four vertex directions $e_1,e_2,e_3,e_4$ of a regular tetrahedron. They satisfy
\begin{equation}
	e_i\cdot e_j=-1/3\quad(i\ne j),\qquad \sum_i e_i=0.
	\label{eq:tetra}
\end{equation}
A symmetric strain tensor $\varepsilon$ is written as a six-dimensional Mandel vector, with three normal strain components and three shear components. First project $\varepsilon$ onto the deviatoric space, written as $\varepsilon_{\mathrm{dev}}=\varepsilon-(\operatorname{tr}\varepsilon/3)I$. For face $k$, the normal projection along $e_k$ is $s_k=e_k^{\mathsf T}\varepsilon_{\mathrm{dev}}e_k$. The projections of the other three directions onto this face are also taken from $\varepsilon_{\mathrm{dev}}$; they are 120 degrees apart and sum to zero. The zero-sequence component of the triplet is always zero, and Clarke projection gives two in-plane components $\alpha_k,\beta_k$. Each face is organized as $(s_k,\alpha_k,\beta_k)$, so four faces give 12 channels.

Call this deviatoric encoding matrix $A_{\mathrm{enc}}$, to distinguish it from the propagation operator $A$ in Section~\ref{sec:op_geometry}. The matrix is $12\times6$, has rank 5, and its null space is the volumetric direction. Together, the 12 channels and the trace provide a complete representation of the symmetric tensor. Under the tight-frame scaling, the five nonzero singular values are all $\sqrt{2}$, and the condition number on the nonzero subspace is 1. The sum of squares of the channels satisfies
\begin{equation}
	\sum_j \mathrm{ch}_j^2=2\lVert\operatorname{dev}\varepsilon\rVert^2.
	\label{eq:tight}
\end{equation}
This identity shows that the encoding has the same length scaling in every direction of the deviatoric space \cite{ref26,ref27,ref28,ref29}. If the $\sqrt{3/2}$ scaling is removed, the five nonzero singular values become $\sqrt{2}$, $\sqrt{2}$, 1.247, 1.247, 1.247. The nonzero-subspace condition number becomes 1.134, and the null space does not change.

\subsection{The Four A4 Generators}
\label{sec:op_generators}

The 12 even permutations of the tetrahedron form the A4 group. In the four-axis encoding, the group acts by transforming faces and components. On the six-dimensional Mandel space, the group action is represented by $6\times6$ matrices. Linear kernels that commute with this group action form a four-dimensional real vector space. A complete basis is given by the following four generators.

\begin{table}[!htbp]
	\centering
	\caption{Properties and roles of the four A4 generators.}
	\label{tab:generators}
	\begin{tabularx}{\textwidth}{@{}ll X@{}}
		\toprule
		Generator & Matrix property & Role \\
		\midrule
		$H$ & Symmetric & Volumetric term; acts on the trace \\
		$D$ & Symmetric & Deviatoric term; keeps zero trace \\
		$B$ & Antisymmetric & Represents rotation-type coupling \\
		$T$ & Symmetric & Symmetric triplet term; combines responses of the three in-plane directions \\
		\bottomrule
	\end{tabularx}
\end{table}

Let $\ell$ be the lag or depth, $q$ the feature branch, and $g$ the generator index. The kernel at each depth and feature branch is expanded in the same basis:
\begin{equation}
	K=\sum_{\ell,q}\sum_g w_{\ell qg}G_g,\qquad G_g\in\{H,D,B,T\}.
	\label{eq:expansion}
\end{equation}
A general $6\times6$ linear kernel has 36 free coefficients. With A4 equivariance, each kernel needs only 4 coefficients, a compression ratio of 9:1. Because the four generators span the complete equivariant kernel space, this reduction keeps every linear A4-equivariant kernel.

The four-axis representation and the tensor product of its triplet part decompose as
\begin{equation}
	\mathbb{R}^4=\mathbf{1}\oplus\mathbf{3},
	\label{eq:decomp4}
\end{equation}
\begin{equation}
	\mathbf{3}\otimes\mathbf{3}=\mathbf{1}\oplus\mathbf{2}\oplus\mathbf{3}\oplus\mathbf{3}.
	\label{eq:decomp33}
\end{equation}
Linear equivariant maps keep the singlet and triplet parts separate. In the triplet tensor product, the trivial representation appears once, so it gives one independent quadratic scalar invariant $N$. Which generators are active also depends on the physical kernel. A cubic elastic stiffness has major symmetry, and its symmetric part is represented by $H,D,T$. The antisymmetric generator $B$ can represent rotation-type coupling in a history response.

\begin{figure}[!htbp]
	\centering
	\includegraphics[width=\linewidth]{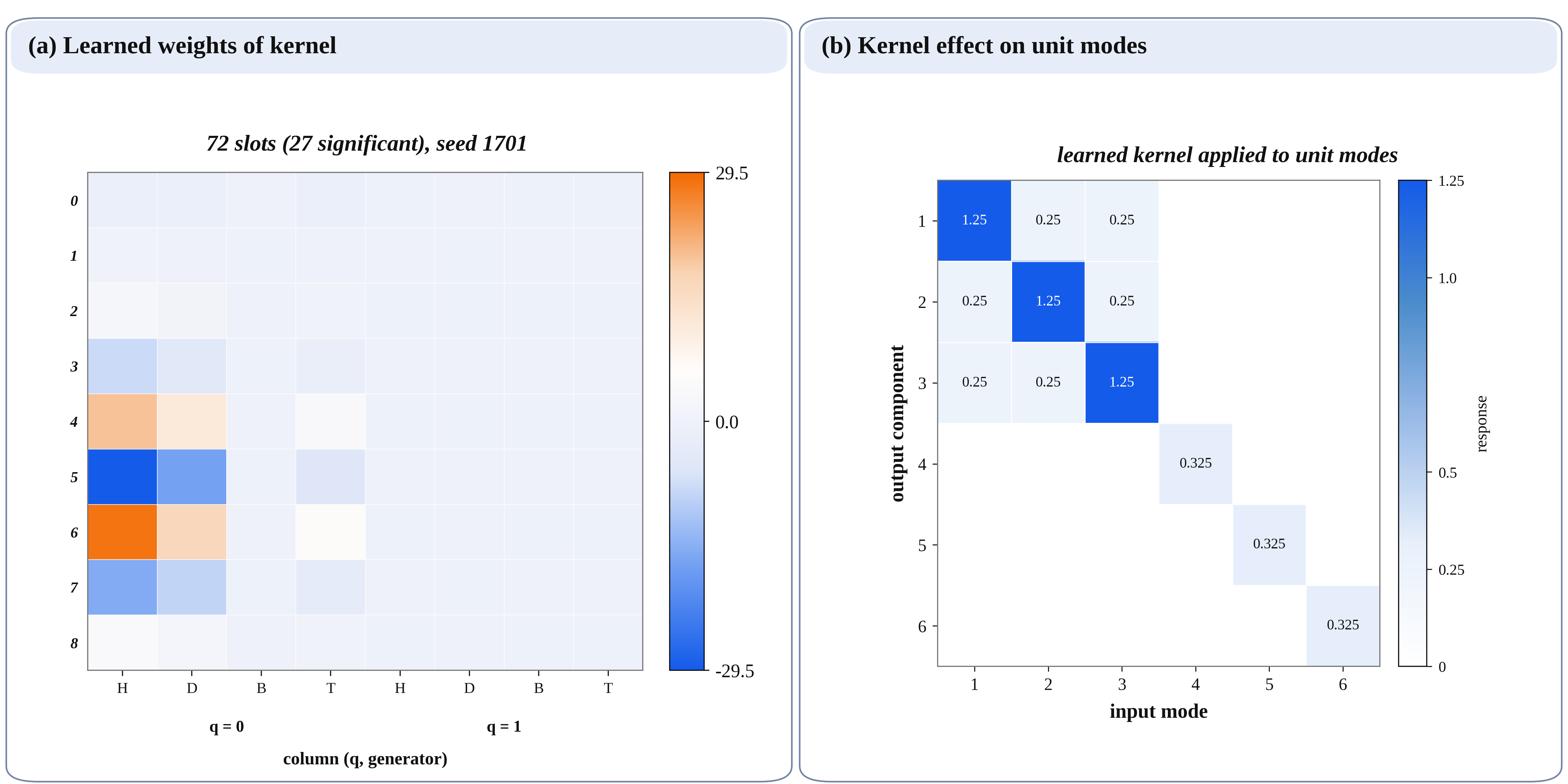}
	\caption{Learned 72 slots (cube, seed 1701). (a) Weight heatmap over 9 depths $\times$ 8 columns ($q=0/1$ $\times$ $H/D/B/T$); 27 are significant, all $q=0$ $H/D/T$; $q=1$ is all zero, and $B$ is zero. (b) Response of the learned $6\times6$ kernel to six unit Mandel modes: normal block diagonal 1.25, normal off-diagonal coupling 0.25, shear block 0.325, corresponding to $A_Z=0.65$. Data: \texttt{fig11\_weights.txt} and \texttt{fig11\_kernel.csv}.}
	\label{fig:11}
\end{figure}

The cubic elastic readout in Figure~\ref{fig:11} agrees with this structure. Of the 72 slots, 27 are significantly nonzero. All of them belong to $H,D,T$ in the $q=0$ branch, with 3 coefficients at each of 9 depths. The other 45 slots have amplitudes below $4.2\times10^{-9}$. These 45 slots include all 36 slots of the other feature branch and the 9 $B$ slots of the $q=0$ branch. This pattern reflects both the linearity and the major symmetry of the cubic elastic kernel.

As a further test, the 18 $B$ slots were set to zero while the 54 active slots of $H,D,T$ were fitted. With 8 seeds (2701--2708), the cube error $L$ changed from $9.65\times10^{-14}$ for the full A4 model to $1.48\times10^{-13}$. For wave2, the one-step and 256-step errors changed from $1.75\times10^{-15}$ and $1.25\times10^{-12}$ to $1.19\times10^{-15}$ and $1.24\times10^{-12}$, a change at the level of fitting noise. In contrast, the hist error rose from $1.20\times10^{-3}$ to 0.382. The role of the antisymmetric channel therefore appears in the loading-history task.

\subsection{The Park Frame and Operator Co-Rotation Transform (OCRT)}
\label{sec:op_park}

The Park frame fixes the action of the field and kernel in the material coordinate system. Let the material frame be a $3\times3$ rotation matrix $R$. The second-order tensor transformation $x\mapsto RxR^{\mathsf T}$ induces a $6\times6$ matrix $R_6$ in Mandel coordinates. The input field is first moved from laboratory coordinates to material coordinates:
\begin{equation}
	x_{\mathrm{mat}}=R_6^{\mathsf T}x_{\mathrm{lab}}.
	\label{eq:park_in}
\end{equation}
After convolution in material coordinates, the output is moved back to laboratory coordinates:
\begin{equation}
	y_{\mathrm{lab}}=R_6y_{\mathrm{mat}}.
	\label{eq:park_out}
\end{equation}
Let the kernel in material coordinates be $W$. For a frame $R$, the equivariant kernel in laboratory coordinates is $W_{\mathrm{lab}}=R_6WR_6^{\mathsf T}$. This conjugation of the kernel with the frame is called the operator co-rotation transform (OCRT).

When the field and the frame rotate together, the input in material coordinates does not change, and the output rotates back together with the field. The same material-frame kernel can therefore handle a change of coordinate system. The common-rotation equivariance residual and the frame estimation under unknown material orientation are reported in Section~\ref{sec:exp_equivariance}.

\subsection{Geometry as an Input}
\label{sec:op_geometry}

For an input field $x$, the output field of the A4--Park neural operator is
\begin{equation}
	\widehat y=x+E^{\mathsf T}
	\sum_{\ell=0}^{8}\sum_{q=0}^{1}
	A^{\ell}D\left(I\otimes W_{\ell q}\right)E\phi_q(x).
	\label{eq:operator_full}
\end{equation}
Here $\phi_q$ denotes the two nonlinear features, $E$ is the analysis basis, $D$ is the difference or integral operator, and $A$ is the propagation operator. Each $6\times6$ kernel is expanded in the A4 generators:
\begin{equation}
	W_{\ell q}=\sum_g w_{\ell qg}G_g.
	\label{eq:kernel_expand}
\end{equation}
Each depth and feature branch has 4 coefficients to identify, giving $9\times2\times4=72$ slots. $E,D,A$ are fixed by the task before fitting. The four-axis encoding enters the kernel through the generator basis $G_g$; it does not change the six-dimensional Mandel representation of the input field. The Park transform is applied before the input enters material coordinates and after the output returns to laboratory coordinates. In the formula, $E,D,A$ are the task geometry in material coordinates. The difference or integral operator $D$, the strain--displacement matrix $B$, and the layer operator $H$ in the geometry input belong to different operator spaces from the generators with the same names in the kernel expansion.

\begin{itemize}
	\item \textbf{Cubic elasticity (cube).} $E=D$ are constants, and $A=1/(1+0.2m^2)$, where $m$ is the wavenumber. The propagation operator is a low-pass filter that suppresses high frequencies.
	\item \textbf{Loading history (hist).} $E=D$ are constants, and $A=(1-0.8S)^{-1}$. The shift operator $S$ generates a causal memory kernel.
	\item \textbf{Uniform wave (wave).} $E$ is the Fourier transform, $D=\Delta t^2BB^{\mathsf T}$, and $A=1.1^2DC_0$, where $C_0$ is the reference stiffness.
	\item \textbf{Layered wave (layer).} The analysis and difference forms of the uniform wave are kept. A layer operator $H$ is added to $A$, and 8 layer harmonics are added to represent coupling across the interface.
\end{itemize}

Low-pass filtering, causal memory, and wave propagation are implemented by different geometry inputs. They act on kernels expanded by the same rule, so material and equation information can be replaced directly while the readout form is kept.

\subsection{Linear Readout and Restricted Approximation}
\label{sec:op_readout}

Once the geometry input and features are fixed, the prediction increment is linear in $w$. For each $(\ell,q,g)$, the contribution of the corresponding generator term to the prediction increment gives one column of the design matrix. Stacking the columns of all samples in the same order gives a matrix $\Psi$, and stacking the target increment $y-x$ gives a vector $r$. The readout coefficients are
\begin{equation}
	w=\underset{w}{\arg\min}\,\lVert\Psi w-r\rVert^2.
	\label{eq:lsq}
\end{equation}
With 72 fixed slots, the fitted target increment, $\Psi w$, is the orthogonal projection of $r$ onto the column space of $\Psi$. If the target increment lies in this column space, it can be represented exactly; the remaining part is the projection residual. This criterion turns representation ability into a computable quantity. The rank, condition number, and training residual of the design matrix can be used together to diagnose the fit.

For the A4-equivariant restricted class built from radial kernels, finite width, and finite lag, a discussion of arbitrary approximation in a function space also requires the number of features or lags to grow with the required accuracy.

\subsection{Difference from the Baselines}
\label{sec:op_diff}

Different models assign parameters to different objects. FNO learns matrix kernels on real Fourier features. DeepONet learns representations in a branch and a trunk network. seq fits structured weights by iterative training. The unified readout puts the task geometry into $E,D,A$ and concentrates the learnable quantities in the generator coefficients. Table~\ref{tab:A1} lists the input, parameters, and solution method of each model.

To identify the structural contribution beyond the geometry input, wave2 uses two controls with the same geometry and the same budget. \textbf{random} keeps the $9\times2\times4$ organization but replaces the four A4 generators with a random basis; it tests the choice of basis. \textbf{dense} reallocates the 72 parameters to 2 depths, 1 feature branch, and 36 free coefficients per kernel; it tests the allocation of parameters. The second change also affects the rank and condition number of the design matrix; diagnostics are given in Table~\ref{tab:A2}.

Section~\ref{sec:exp} uses one-step and long-time errors to measure the effect of the kernel basis and parameter allocation, uses the common-rotation residual to test the Park frame and OCRT, and changes the geometry input and refits the coefficients to study the cross-task behavior of the same readout form.

\section{Experiments}
\label{sec:exp}

\subsection{Setup}
\label{sec:exp_setup}

The experiments cover cubic elasticity (cube), loading history (hist), one- to three-dimensional uniform waves (wave1, wave2, wave3), and two- and three-dimensional two-layer media (layer2, layer3). The base setting has 144 training samples and 60 test samples. Each random seed generates its own training and test sets. All models are fitted on one-step labels; long-horizon rollout is used only for evaluation.

\textbf{Grids.} cube and hist are trained and tested on 64 points. The 864-parameter branch evaluates wave tasks on 16, 32, and 64 grids. The computation graph used by the unified readout is built on $10\times10$ nodes, and the two-dimensional wave evaluation uses this grid. The three-dimensional grid benchmark is trained on $16^3$ and tested on $32^3$ and $64^3$. Errors in Table~\ref{tab:main} and Table~\ref{tab:unified} are compared within their own model and grid setting.

\textbf{Random seeds.} The A4 and ortho comparisons, together with the paired comparisons of seq, FNO, and DeepONet, use 2701--2708. The unified readout uses 1701--1708. Each group has 8 seeds. Paired differences are computed within the same group. Seeds for the generator ablation, the three-dimensional grid benchmark, and the single-crystal application are given in Sections~\ref{sec:op_generators}, \ref{sec:exp_3d}, and \ref{sec:app}.

\subsection{Main Results}
\label{sec:exp_main}

With 864 parameters, the same number of training steps, and the same loss, seq gives the lowest mean relative $L_2$ error on the four tasks in Table~\ref{tab:main}. After pairing by seed, the seq error is lower than the corresponding FNO error for every seed on all four tasks. Paired differences and their spread are given in Table~\ref{tab:A3}.

\begin{table}[!htbp]
	\centering
	\caption{Main results (relative $L_2$ error, \%, 8 seeds).}
	\label{tab:main}
	\begin{tabular}{@{}lrrr@{}}
		\toprule
		Task & seq & FNO & DeepONet \\
		\midrule
		cube & 1.185 & 2.227 & 11.617 \\
		hist & 9.48 & 21.34 & 46.92 \\
		wave1 & 0.053 & 0.174 & 0.617 \\
		wave2 & 0.097 & 0.160 & 1.171 \\
		\bottomrule
	\end{tabular}
\end{table}

\begin{figure}[!htbp]
	\centering
	\includegraphics[width=\linewidth]{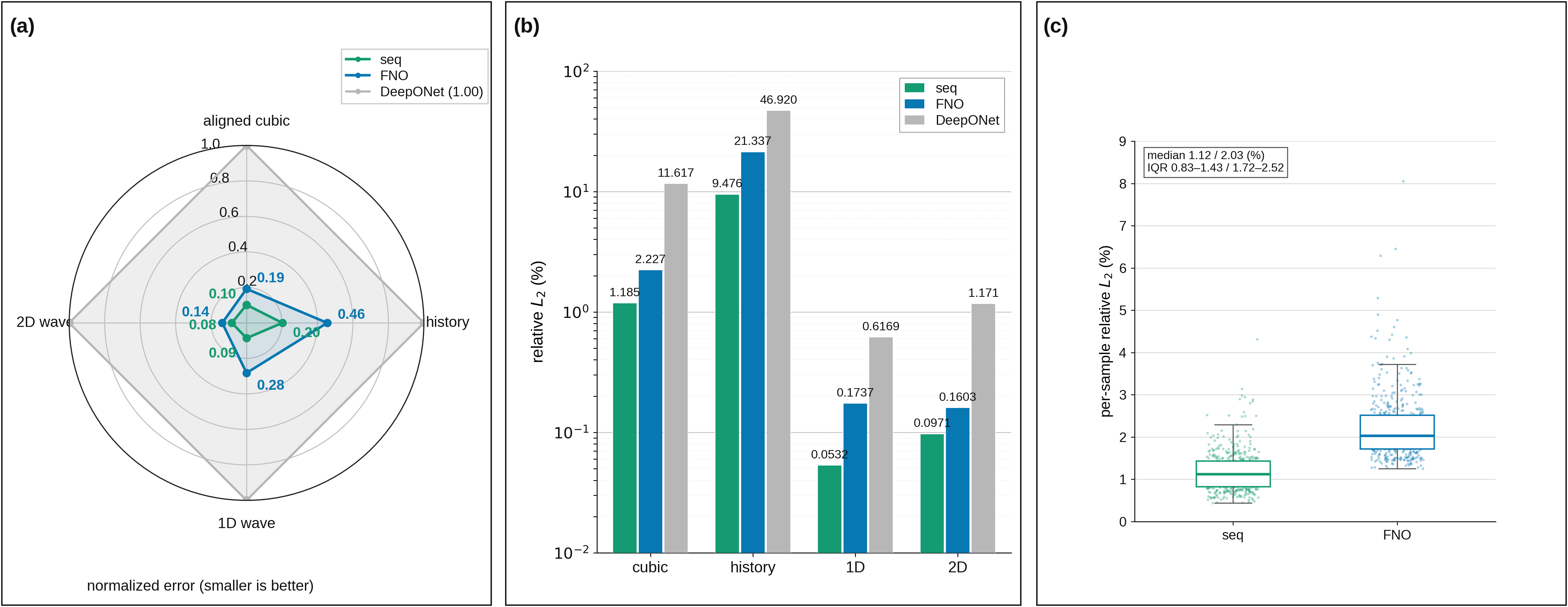}
	\caption{Main results (8 seeds). (a) Normalized relative $L_2$ radar over four tasks. (b) Raw errors for cube, hist, 1D wave, and 2D wave. (c) Per-sample cube errors (8 trainings $\times$ 60 test samples $=$ 480 observations per model). All baselines have 864 parameters; errors are relative to their references.}
	\label{fig:3}
\end{figure}

Figure~\ref{fig:3}(a) compares cross-task performance with a normalized radar chart, and Figure~\ref{fig:3}(b) gives the raw errors as a bar chart. Figure~\ref{fig:3}(c) compares the per-sample distribution for cube. Each model is trained 8 times, and 60 test samples are evaluated each time, for 480 error observations. The median for seq is 1.119\%, with an interquartile range of 0.83\%--1.43\%. The median for FNO is 2.030\%, with an interquartile range of 1.72\%--2.52\%. The two interquartile ranges are separate, so the difference also appears in the middle of the distribution.

\subsection{Unified Readout}
\label{sec:exp_unified}

The encoding and readout form are kept fixed. $E,D,A$ are set for each task, and the coefficients are refitted. The results are given in Table~\ref{tab:unified}. cube and hist report one-step errors. Uniform and layered waves report both one-step and 256-step rollout errors. Wavefield errors measure agreement with the generating spectral solution.

\begin{table}[!htbp]
	\centering
	\caption{Unified readout (relative $L_2$ error, fraction, 8 seeds, 1701--1708).}
	\label{tab:unified}
	\begin{tabular}{@{}lrr@{}}
		\toprule
		Task & One-step error & 256 steps \\
		\midrule
		cube & $1.0\times10^{-13}$ & --- \\
		hist & $1.18\times10^{-3}$ & --- \\
		wave2 & $1.97\times10^{-15}$ & $1.25\times10^{-12}$ \\
		wave3 & $2.53\times10^{-15}$ & $1.30\times10^{-12}$ \\
		layer2 & $3.85\times10^{-15}$ & $1.39\times10^{-12}$ \\
		layer3 & $3.71\times10^{-15}$ & $1.15\times10^{-12}$ \\
		\bottomrule
	\end{tabular}
\end{table}

\textbf{Same-geometry controls.} The one-step errors of the four wave tasks are all at the $10^{-15}$ level, and the 256-step errors are at the $10^{-12}$ level. For wave2, replacing the A4 generators with a random basis raises the one-step error of random to $1.51\times10^{-2}$ and the 256-step error to $1.48\times10^{4}$. Reallocating the same parameter budget gives dense one-step and 256-step errors of $2.41\times10^{-5}$ and $8.61\times10^{-3}$. Against the generating spectral solution, the error ratios of dense to the A4 kernel are $1.22\times10^{10}$ for one step and $6.89\times10^{9}$ for 256 steps, a difference of about 10 orders of magnitude.

\textbf{Independent discrete reference.} The fitted readout is frozen. A fourth-order periodic finite difference scheme and velocity--Verlet integration recompute the wave2 test fields on a $160\times160$ grid with $dt=\mathrm{DT}/80$, and the result is sampled onto the $10\times10$ evaluation grid. Eight seeds are used, with 2 samples per seed, for 16 samples. Table~\ref{tab:A4} gives the error ranges of the three kernels relative to this reference. The A4 one-step error is $2.5\times10^{-6}$--$3.9\times10^{-6}$, and the 256-step error is $5.5\times10^{-4}$--$6.9\times10^{-4}$; both are the lowest of the three. The corresponding dense-model errors are $2.1\times10^{-5}$--$2.9\times10^{-5}$ and $7.5\times10^{-3}$--$1.05\times10^{-2}$, approximately 6--11 times and 11--19 times the respective A4 errors for one-step and 256-step predictions.

Changing the reference discretization keeps the error ranking of the three kernels but changes the error ratios substantially. The grid difference of the reference itself and its effect on the interpretation of the errors are discussed in Section~\ref{sec:disc_limits}. The reproduction script is \texttt{independent\_wave2.py}.

\subsection{Ablation}
\label{sec:exp_ablation}

\begin{figure}[!htbp]
	\centering
	\includegraphics[width=\linewidth]{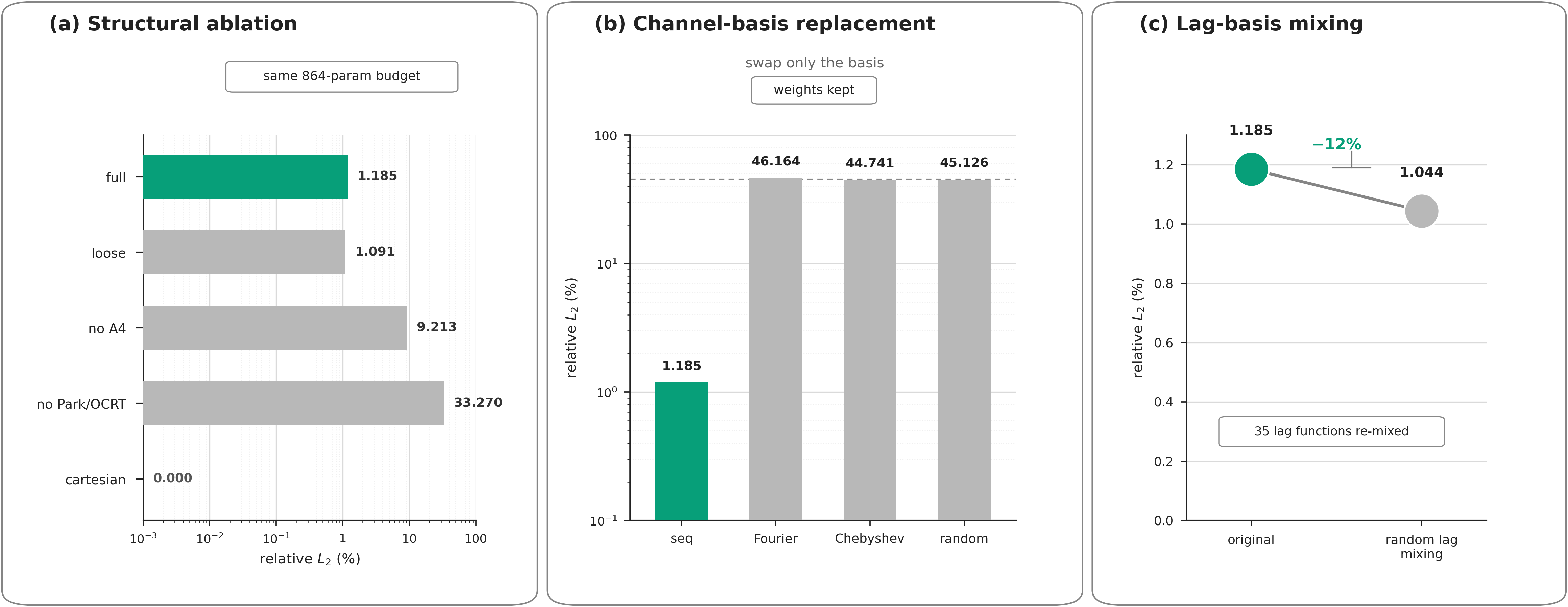}
	\caption{Ablation (864-parameter seq branch). (a) Structural ablation: full, loose, noA4, no Park frame/OCRT, Cartesian. (b) Channel-basis replacement with weights kept: Fourier, Chebyshev, random. (c) Lag-basis mixing. Errors are relative $L_2$ (\%); the full cube model is 1.185\%.}
	\label{fig:4}
\end{figure}

Figure~\ref{fig:4} examines the 864-parameter seq branch from three directions: structural constraints, coordinate representation, and basis choice. The full model has a cube prediction error of 1.185\%. Relaxing the tight frame to a loose frame gives 1.09\%. Removing the A4 constraint raises the error to 9.21\%. Removing the Park frame and OCRT raises it to 33.27\%. These results show that, in the aligned cubic task, kernel symmetry and the choice of frame matter more than the tight-frame scaling.

\textbf{Equivalent coordinates and direct basis change.} Rewriting the trained $W$ with equivalent Cartesian generators gives a one-step kernel-rewrite error at machine precision. This error measures the consistency of the same four-dimensional equivariant kernel in two coordinate systems. If the trained weights are kept fixed and only the four-axis channel basis is replaced by a Fourier, Chebyshev, or random basis, the prediction errors become 46.16\%, 44.74\%, and 45.13\%, respectively. This control measures how well the existing weights match the replacement coordinates. Shuffling the lag basis gives an error of 1.044\%, 12\% lower than the original, which suggests possible redundancy among the lag functions.

\textbf{Symmetry and task conditions.} On the tilted cubic task trained with the tilt protocol, the full model and the model without A4 (noA4) have errors of 33.06\% and 9.00\%. On the transversely isotropic (TI) task, the corresponding errors are 23.36\% and 9.13\%. Compared with the aligned cubic task, the ordering of the two errors is reversed. Figure~\ref{fig:6}(b) separately examines the case where a model trained on cube is tested directly on a tilted cubic material.

\subsection{Equivariance and Frame Estimation}
\label{sec:exp_equivariance}

\begin{figure}[!htbp]
	\centering
	\includegraphics[width=0.82\linewidth]{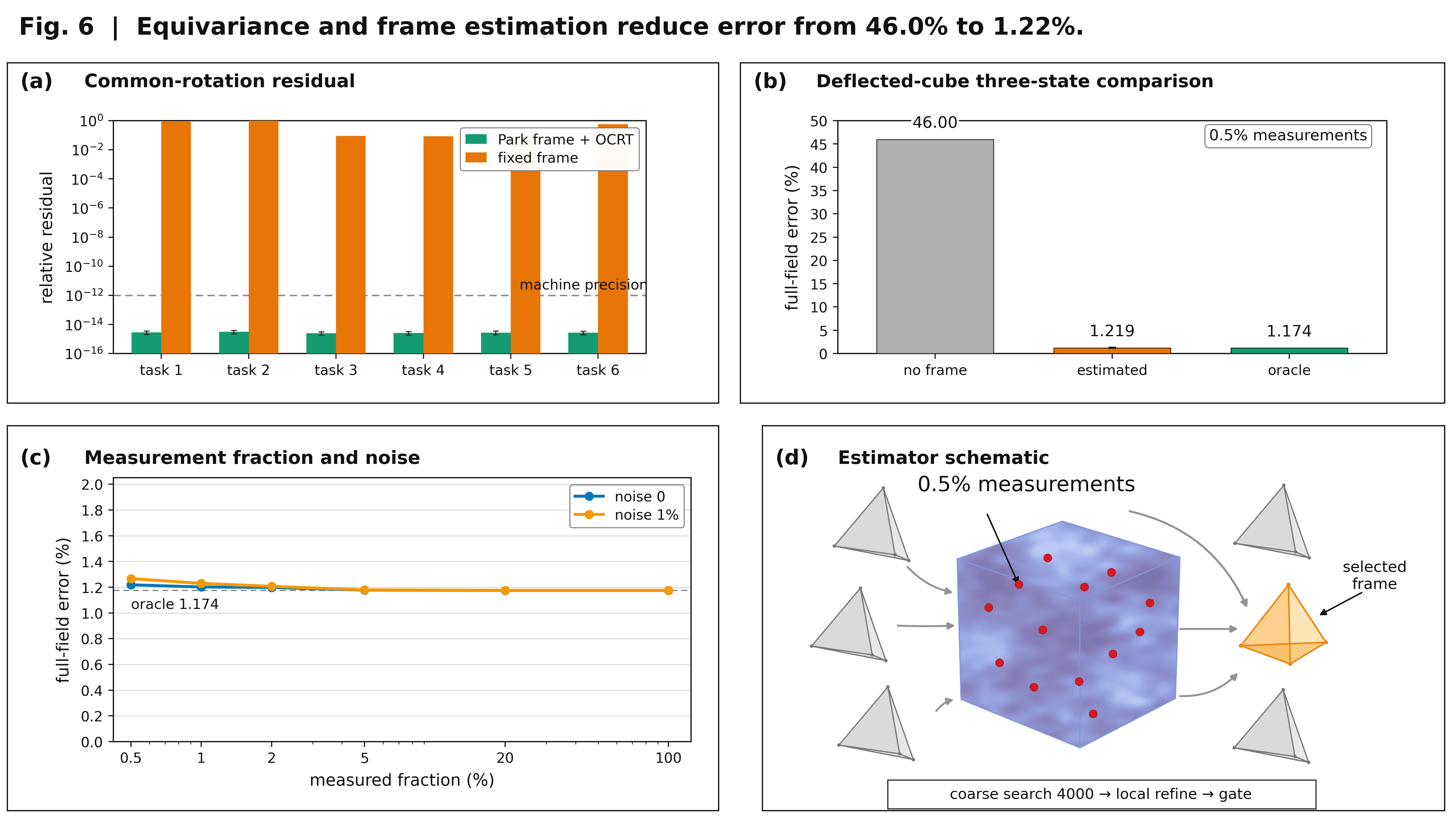}
	\caption{Equivariance and frame estimation. (a) Common-rotation residual for six tasks: Park frame $+$ OCRT vs fixed laboratory frame. (b) Deflected-cube error without a frame, with a 0.5\% measurement-estimated frame, and with the oracle frame. (c) Measurement fraction and 1\% noise. (d) Estimator schematic (4000 coarse candidates $+$ local refinement $+$ validation gate). 8 seeds; 46.00\%$\to$1.219\% (estimated) and 1.174\% (oracle).}
	\label{fig:6}
\end{figure}

Figure~\ref{fig:6}(a) compares the equivariance residual when the field and frame rotate together. With 8 seeds, the per-task residual of the Park frame and OCRT over the six tasks is $2.4\times10^{-15}$--$3.1\times10^{-15}$, and the cube mean is $2.78\times10^{-15}$. The overall mean over the six tasks is $2.7\times10^{-15}$, and the largest per-seed value is $4.0\times10^{-15}$. A fixed laboratory frame gives residuals of 0.085--1.833.

Figure~\ref{fig:6}(b) examines material-orientation identification separately. When a model trained on cube predicts the response of a tilted cubic material, the full-field error without a material frame is 46.00\%. With about 0.5\% response measurements used to estimate the frame, the error drops to 1.219\%, close to 1.174\% when the true frame is given.

The frame estimator uses the fact that the 60 test samples share one material orientation. From $60\times64=3840$ response points, 19 points are drawn: 9 for fitting and 10 for validation. A coarse search over 4000 candidate rotations is followed by 6 local refinements. The estimated frame is accepted when its validation error is at least 20\% lower than that of the identity frame. The measurement points are used only for frame estimation; the final full-field error includes them.

Figure~\ref{fig:6}(c) gives the relation between measurement fraction and error. As the fraction rises from 0.5\% to 100\%, the error falls from 1.219\% to 1.175\% and levels off after 5\%. With 1\% measurement noise, the error at 0.5\% is 1.267\%, and the result after 5\% is close to the noise-free case.

\subsection{Long-Horizon Rollout Error}
\label{sec:exp_rollout}

\begin{figure}[!htbp]
	\centering
	\includegraphics[width=0.82\linewidth]{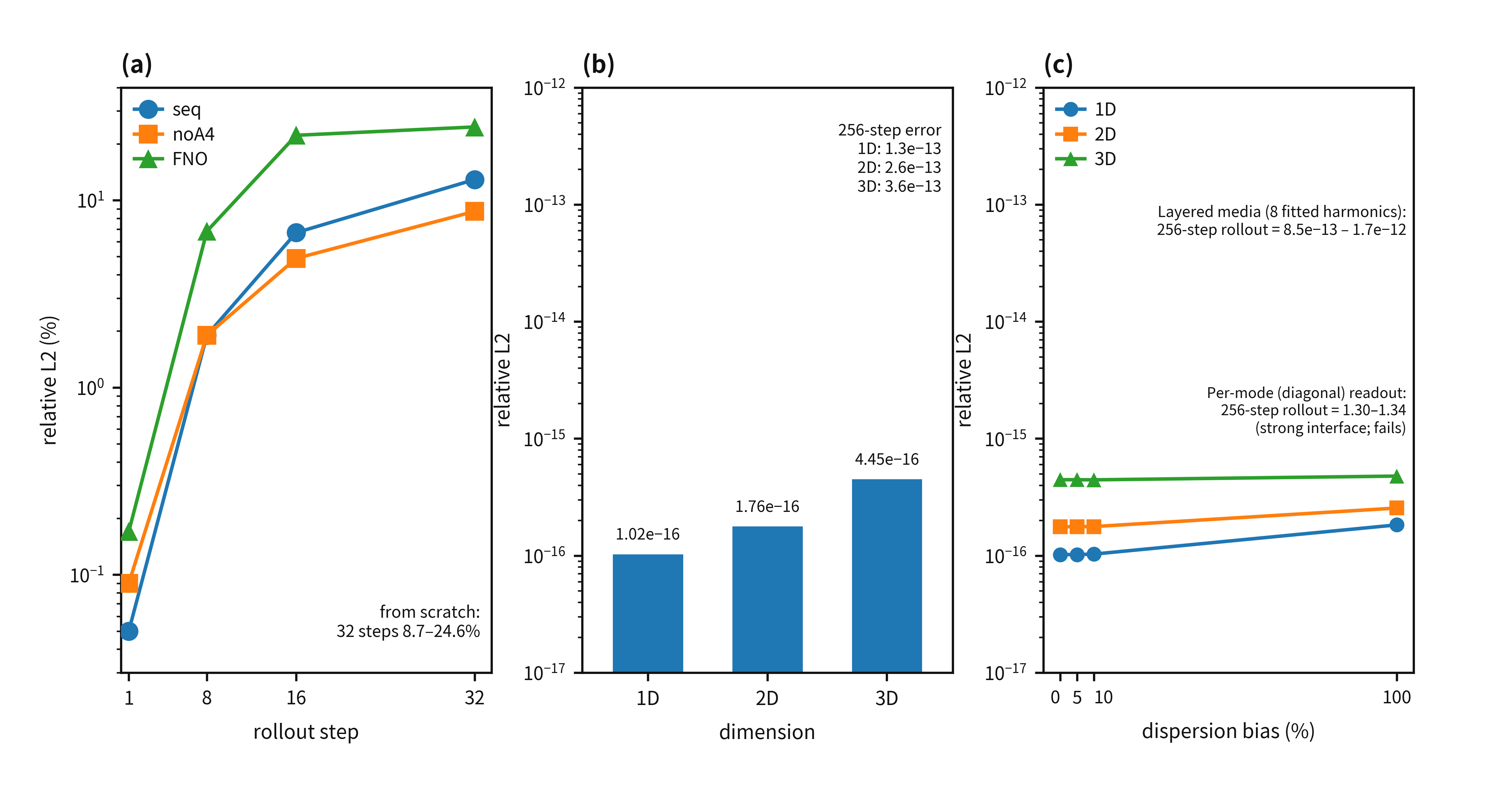}
	\caption{Long-horizon rollout error. (a) Rollout error of seq, noA4, and FNO on the 1D wave. (b) One-step and 256-step errors of dispersion-prior plus per-mode diagonal correction in 1D/2D/3D uniform media. (c) Correction under 0/5/10/100\% prior bias, and per-mode correction vs 8 layer harmonics for strong layering. Errors are relative to the generating spectral solution.}
	\label{fig:5}
\end{figure}

Autoregressive rollout feeds the current output back as the next input. Figure~\ref{fig:5} compares the error growth of direct training and training with a propagation prior. In the one-dimensional wave task, the relative $L_2$ errors of seq, noA4, and FNO at 32 steps are 12.90\%, 8.72\%, and 24.63\%. All three curves rise with the number of steps.

\textbf{Uniform media.} The dispersion relation gives the dependence of propagation on wavenumber. Using this relation as a prior, the diagonal correction of the propagation operator is identified mode by mode from one-step labels. The one-step errors in one, two, and three dimensions are $1.02\times10^{-16}$, $1.76\times10^{-16}$, and $4.45\times10^{-16}$. The 256-step errors are $1.25\times10^{-13}$, $2.57\times10^{-13}$, and $3.61\times10^{-13}$. When the dispersion prior is biased by 5\%, 10\%, and 100\%, the corrected one-step error remains $1.0\times10^{-16}$--$4.8\times10^{-16}$. In this identification scheme, the prior bias affects initialization, while the final diagonal coefficients are set by one-step labels.

\textbf{Strongly layered media.} Interface coupling changes the effect of the mode-by-mode correction. Correcting only the diagonal terms gives a 256-step error of 1.30--1.34. Adding 8 layer harmonics to represent coupling across the interface lowers the error to $8.5\times10^{-13}$--$1.7\times10^{-12}$. The difference between uniform and strongly layered media shows that long-time prediction depends on whether the propagation representation contains the dominant mode coupling.

\subsection{Three-Dimensional Benchmark}
\label{sec:exp_3d}

\begin{figure}[!htbp]
	\centering
	\includegraphics[width=\linewidth]{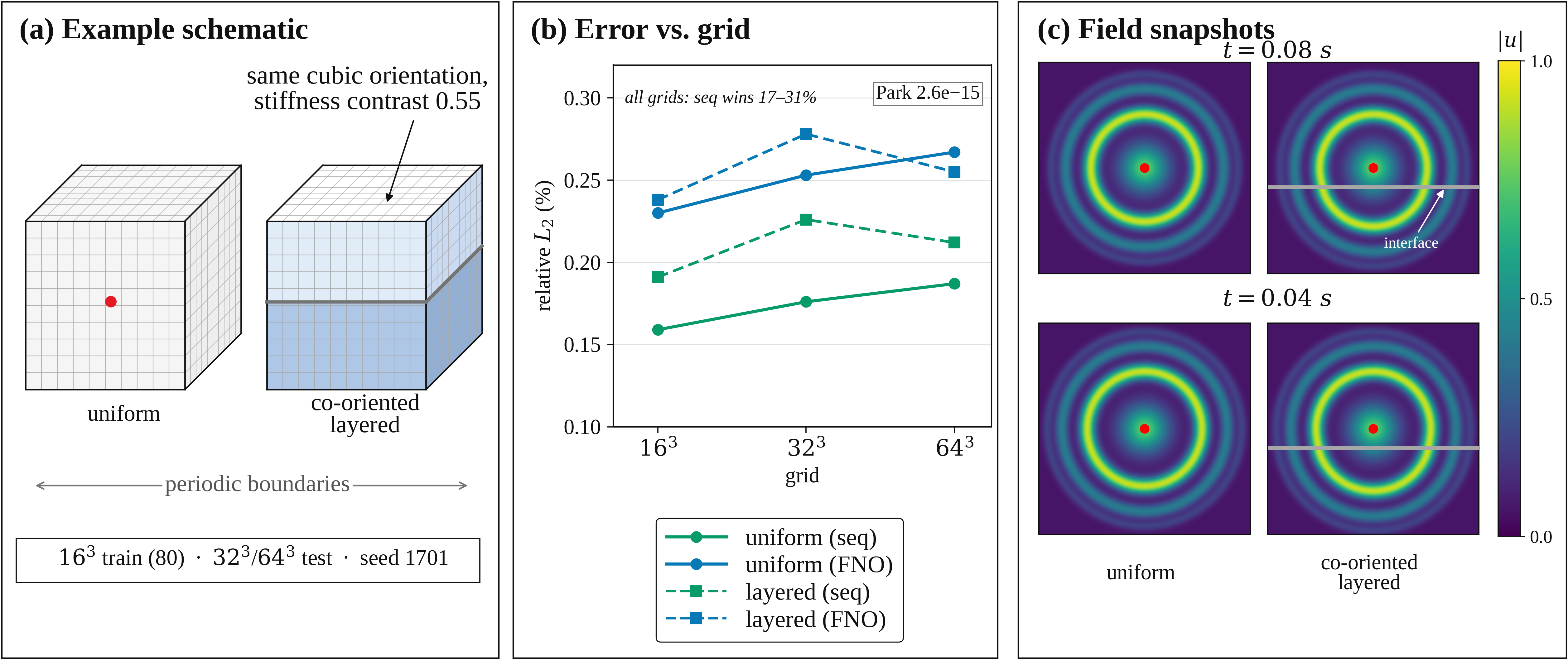}
	\caption{3D wave benchmark. Gaussian pulse; $16^3$ training with 80 samples; $32^3$/$64^3$ testing; seed 1701, single run. (a) Uniform and co-oriented layered schematics. (b) Relative $L_2$ errors of seq and FNO on three grids. (c) Field snapshots at $t=0.08$ s and $t=0.04$ s. seq is lower than FNO in both media, with a 17\%--31\% relative reduction.}
	\label{fig:9}
\end{figure}

The three-dimensional benchmark uses a Gaussian pulse as the initial field and a single run with seed 1701. Figure~\ref{fig:9} reports results in the order of a $16^3$ training grid and $32^3$ and $64^3$ test grids.

In a uniform medium, the seq errors are 0.159\%, 0.176\%, and 0.187\%, and the FNO errors are 0.230\%, 0.253\%, and 0.267\%. In a layered medium with the same orientation, the seq errors are 0.191\%, 0.226\%, and 0.212\%, and the FNO errors are 0.238\%, 0.278\%, and 0.255\%. On all three grids and in both media, seq has a lower error than FNO, with a relative reduction of 17\%--31\%.

\subsection{Limits of Applicability}
\label{sec:exp_limits}

\begin{figure}[!htbp]
	\centering
	\includegraphics[width=\linewidth]{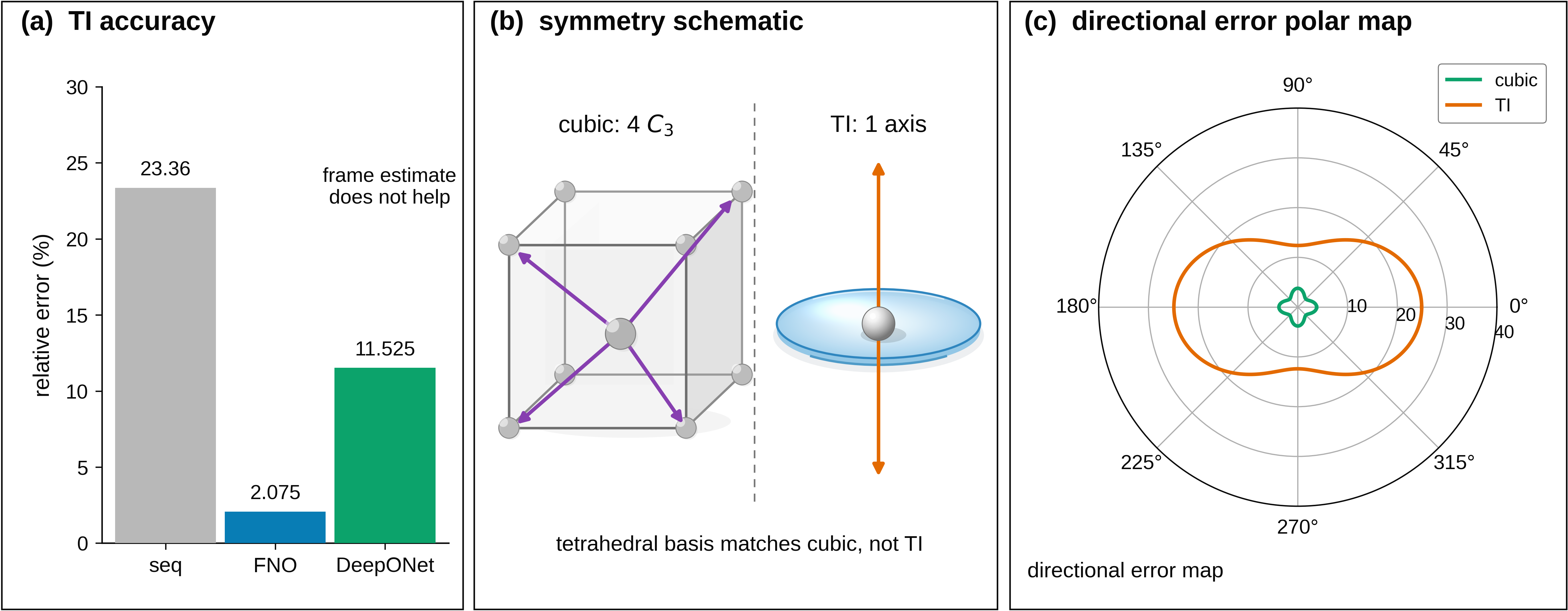}
	\caption{TI negative case. (a) TI errors of seq, FNO, and DeepONet. (b) Four C3 axes of the cubic lattice vs one TI axis. (c) Directional error polar maps for cubic and TI. A4 matches cubic symmetry, not TI.}
	\label{fig:7}
\end{figure}

When the material symmetry class changes, the relative performance of seq and FNO changes. On the TI task, the errors of seq, FNO, and DeepONet are 23.36\%, 2.075\%, and 11.525\%. Figure~\ref{fig:7} gives the corresponding directional error polar plots. On the orthorhombic (ortho) task, the seq and FNO errors are 33.59\% and 2.074\%.

\begin{figure}[!htbp]
	\centering
	\includegraphics[width=\linewidth]{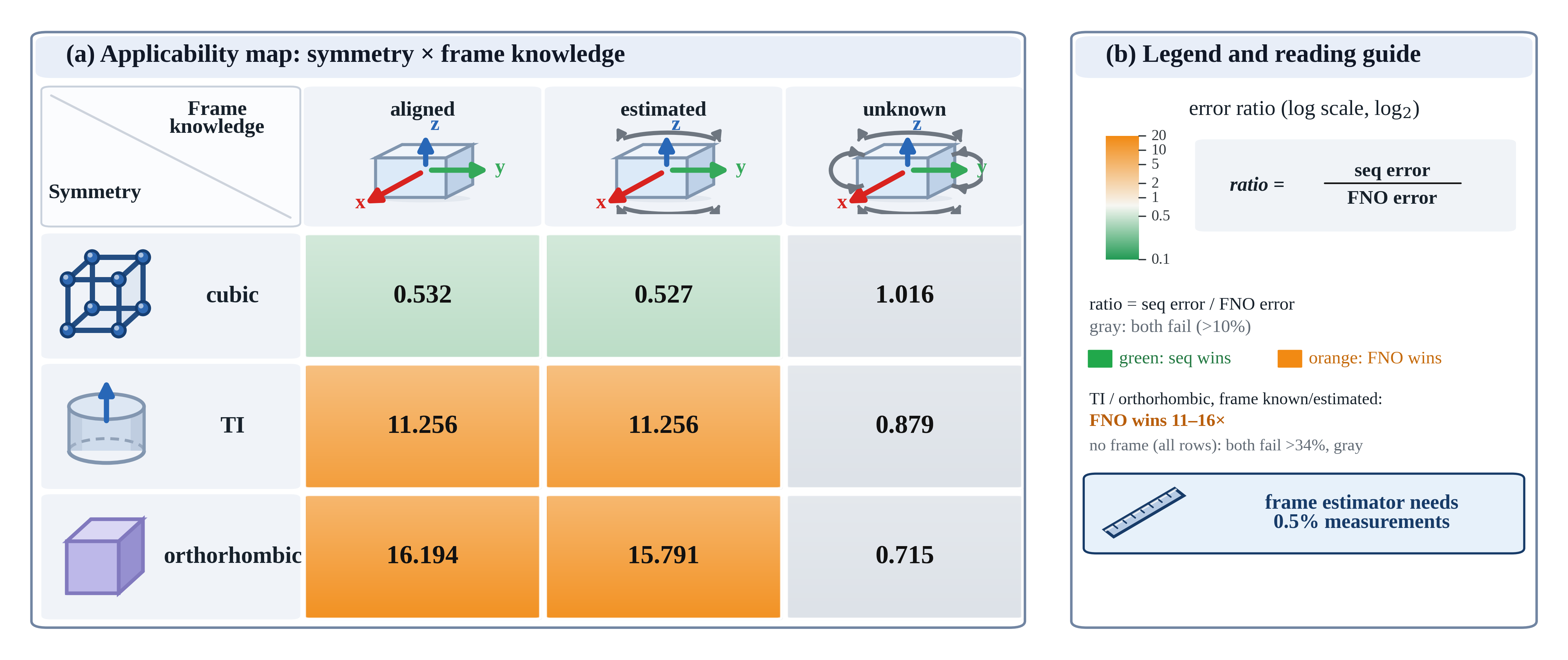}
	\caption{Applicability map. (a) Rows: cubic, TI, orthorhombic. Columns: aligned, 0.5\% measurement-estimated, unknown. Cells show the seq/FNO error ratio ($<$1 favors seq; gray means both fail). (b) Reading guide and colors. With known or estimated frames, FNO wins by 11--16$\times$ on TI/ortho; without a frame, both are about 46\% on cubic.}
	\label{fig:10}
\end{figure}

Figure~\ref{fig:10} organizes the results by material symmetry class, with each row representing a different class. The three columns correspond to a known frame (aligned), a frame estimated by the sparse-measurement scheme of Section~\ref{sec:exp_equivariance} (estimated), and no frame (unknown). The ratio is the seq error divided by the FNO error; a ratio below 1 means seq has the lower error. For cubic materials, the three ratios are 0.532, 0.527, and 1.016. For TI they are 11.256, 11.256, and 0.879. For orthorhombic they are 16.194, 15.791, and 0.715.

When the frame is known or can be estimated, the seq error on cubic materials is about half the FNO error, while on TI and orthorhombic materials it is 11--16 times the FNO error. Without a frame, both models have errors around 46\% on cubic materials. On TI and orthorhombic materials, the absolute errors of both models are also large. The ratios in the no-frame column therefore need to be read together with the absolute errors.

Figure~\ref{fig:11} can also be used to identify the cubic material response from the readout coefficients. For unit modes, the normal block diagonal is 1.25, the normal off-diagonal coupling is 0.25, and the shear block response is 0.325. The corresponding Zener anisotropy ratio is
\begin{equation}
	A_Z=\frac{2\times0.325}{1.25-0.25}=0.65.
	\label{eq:zener_readout}
\end{equation}
For the same normal response, an isotropic material would have a shear block of 0.50. The identified result therefore corresponds to a cubic anisotropic medium with a low shear stiffness.

\subsection{Cost}
\label{sec:exp_cost}

\begin{figure}[!htbp]
	\centering
	\includegraphics[width=\linewidth]{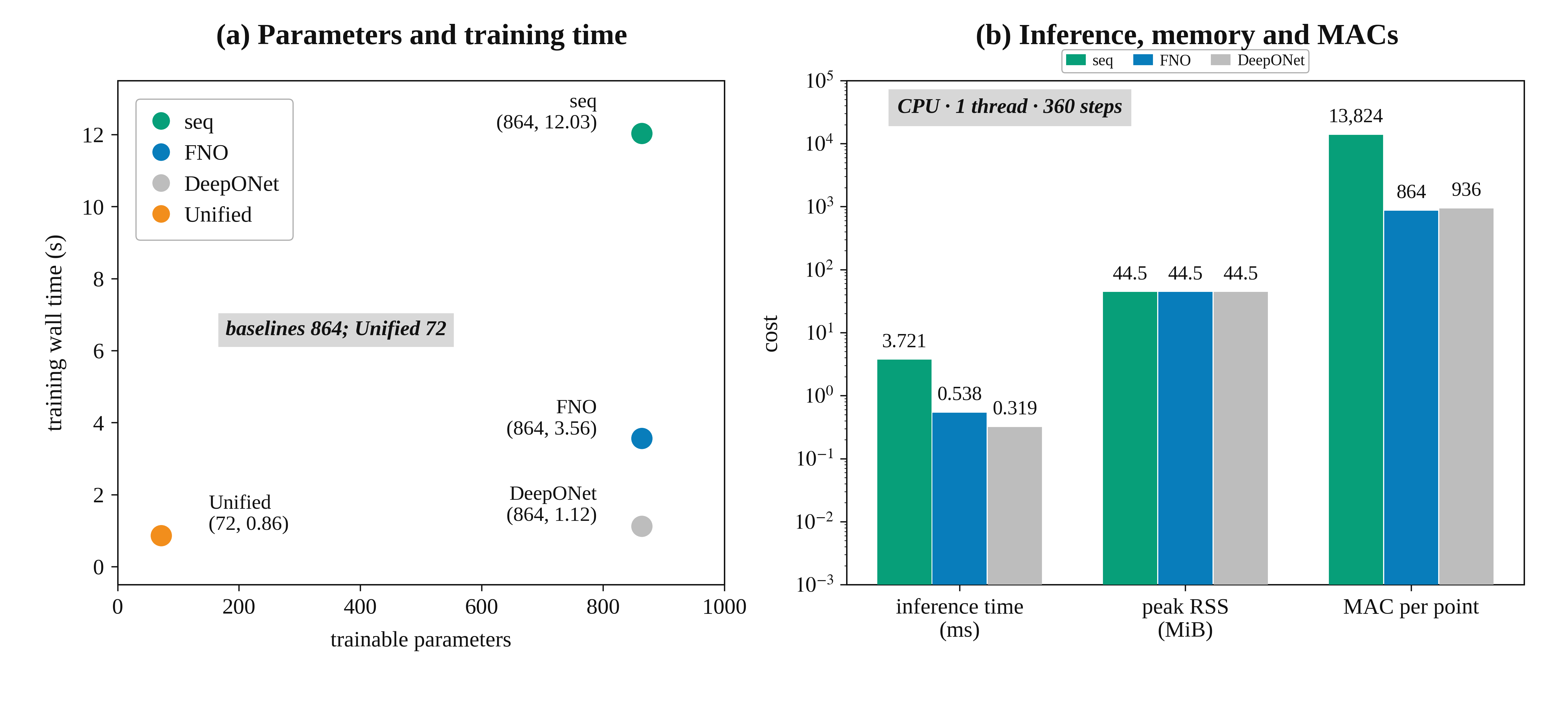}
	\caption{Cost (single CPU thread). (a) Parameters vs training time: seq/FNO/DeepONet have 864 each; Unified has 72 slots and 0.86 s. (b) Inference time, peak RSS, and MAC/point (batch 12$\times$64, 360 repetitions). seq inference is about 6.92$\times$ FNO; fewer parameters do not imply faster inference.}
	\label{fig:8}
\end{figure}

Figure~\ref{fig:8} and Table~\ref{tab:cost} summarize the number of learnable parameters, training and inference time, peak memory, and multiply-adds per point. The three 864-parameter models are tested on a single CPU thread with batch size 12, a 64-point grid, and 360 repeated inference runs.

\begin{table}[!htbp]
	\centering
	\caption{Cost (single CPU thread, batch 12$\times$64).}
	\label{tab:cost}
	\small
	\begin{tabular}{@{}lrrrrr@{}}
		\toprule
		Model & Parameters & Training s & Inference ms & Peak memory MiB & MAC/point \\
		\midrule
		seq & 864 & 12.03 & 3.721 & 44.5 & 13\,824 \\
		FNO & 864 & 3.56 & 0.538 & 44.5 & 864 \\
		DeepONet & 864 & 1.12 & 0.319 & 44.5 & 936 \\
		\bottomrule
	\end{tabular}
\end{table}

All three baselines are trained with 360 Adam steps. Under the same test conditions, the seq inference time is about 6.92 times that of FNO. The 72-slot unified readout is fitted by one closed-form least-squares solve and takes 0.86 s to train.

The unified readout processes 12 samples on the wave2 $10\times10$ evaluation grid, for 1200 points. One forward pass takes 0.244 ms, or 0.203 $\mu$s per point, which is lower than the per-point cost of the three models in Table~\ref{tab:cost}. This conversion describes per-point cost on different grids; end-to-end timing comparisons use the same grid and batch size.

\section{Application: Five Cubic Single Crystals}
\label{sec:app}

Tungsten and copper have the same cubic symmetry, but their Zener anisotropy ratios lie at opposite ends of this material set. Five cubic single crystals are studied with the same operator architecture: tungsten (W), aluminum (Al), silicon (Si), nickel (Ni), and copper (Cu). The prediction error is examined as the anisotropy strength changes. Then the elastic constants of tungsten and copper are exchanged to build the propagation operator, and the question is whether refitting the readout can compensate for the material mismatch.

\textbf{From elastic constants to the propagation operator.} The elastic constants of the five crystals are taken from a published handbook \cite{ref41} and listed in Table~\ref{tab:A5}. Material differences are described by the Zener anisotropy ratio
\begin{equation}
	A_Z=\frac{2C_{44}}{C_{11}-C_{12}}.
	\label{eq:zener}
\end{equation}
For W, Al, Si, Ni, and Cu, $A_Z$ is 1.00, 1.22, 1.56, 2.50, and 3.21. The set covers a range from nearly isotropic to strongly anisotropic. For each material, $C_{11}$ is normalized to 1.25, while $C_{12}/C_{11}$ and $C_{44}/C_{11}$ are kept unchanged. The dimensionless wave equation brings the material difference into the propagation operator $A$ through these two ratios.

\textbf{Computation and evaluation.} The reference field is computed by the exact Fourier--Galerkin propagator of each material on a two-dimensional plane-strain section. The initial condition is the same as in wave2. The five materials use the same four-axis encoding, kernel basis, and 72-slot unified readout; the coefficients are fitted separately for each material. Each material uses 144 one-step training samples and 60 test samples. One-step prediction is evaluated on a $10\times10$ grid, and 256-step rollout uses 12 test initial fields. Table~\ref{tab:crystals} gives the mean relative error over 8 seeds (2701--2708); the reference is the generating spectral solution of each material.

\begin{table}[!htbp]
	\centering
	\caption{Five cubic single crystals (8 seeds; relative $L_2$ error as a fraction; 1.23 means 123\%).}
	\label{tab:crystals}
	\footnotesize
	\setlength{\tabcolsep}{4pt}
	\begin{tabular}{@{}lrrrrrrr@{}}
		\toprule
		Material & $A_Z$ & A4 one-step & A4 256-step & random one-step & random 256-step & dense one-step & dense 256-step \\
		\midrule
		W & 1.00 & $1.49\times10^{-15}$ & $1.04\times10^{-12}$ & $1.06\times10^{-2}$ & 1.23 & $2.96\times10^{-5}$ & $8.72\times10^{-3}$ \\
		Al & 1.22 & $1.93\times10^{-15}$ & $1.29\times10^{-12}$ & $6.09\times10^{-3}$ & 0.989 & $3.40\times10^{-5}$ & $1.14\times10^{-2}$ \\
		Si & 1.56 & $1.76\times10^{-15}$ & $9.93\times10^{-13}$ & $4.96\times10^{-3}$ & 0.684 & $3.56\times10^{-5}$ & $1.30\times10^{-2}$ \\
		Ni & 2.50 & $1.60\times10^{-15}$ & $7.83\times10^{-13}$ & $3.98\times10^{-3}$ & 0.847 & $4.61\times10^{-5}$ & $1.06\times10^{-2}$ \\
		Cu & 3.21 & $1.63\times10^{-15}$ & $1.44\times10^{-12}$ & $6.47\times10^{-3}$ & 1.11 & $4.97\times10^{-5}$ & $1.94\times10^{-2}$ \\
		\bottomrule
	\end{tabular}
\end{table}

\begin{figure}[!htbp]
	\centering
	\includegraphics[width=\linewidth]{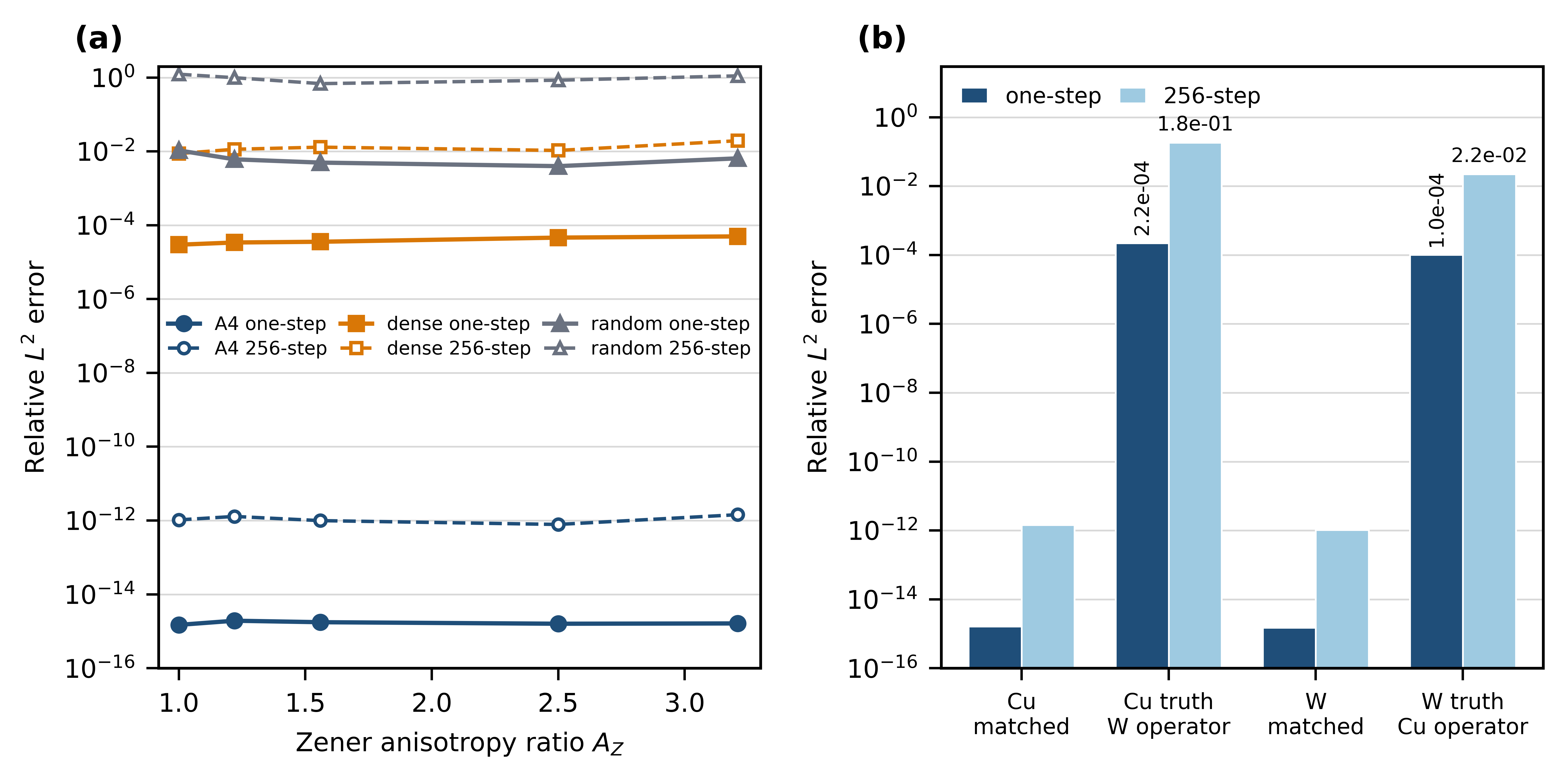}
	\caption{Five cubic single crystals (8 seeds, 2701--2708). (a) One-step and 256-step errors of A4, dense, and random over $A_Z=1.00$--3.21. (b) Material mismatch: Cu/W and W/Cu with matched and wrong propagation operators. A4 one-step $1.49$--$1.93\times10^{-15}$, 256-step $7.83\times10^{-13}$--$1.44\times10^{-12}$; mismatch is more than 10 orders higher. Reference fields use published elastic constants and the exact Fourier--Galerkin propagator.}
	\label{fig:12}
\end{figure}

\textbf{Cross-material prediction.} For every crystal, the A4 kernel has the lowest one-step and 256-step errors in Table~\ref{tab:crystals}. The one-step error is $1.49\times10^{-15}$--$1.93\times10^{-15}$, and the 256-step error is $7.83\times10^{-13}$--$1.44\times10^{-12}$. Figure~\ref{fig:12}(a) shows that, as $A_Z$ rises from 1.00 to 3.21, the two error curves stay at the $10^{-15}$ and $10^{-12}$ levels and do not rise monotonically.

Under the same geometry, random has one-step and 256-step errors of $3.98\times10^{-3}$--$1.06\times10^{-2}$ and 0.684--1.23, and dense has $2.96\times10^{-5}$--$4.97\times10^{-5}$ and $8.72\times10^{-3}$--$1.94\times10^{-2}$. Relative to the generating spectral solution, the errors of random and dense are about 12 and 10 orders of magnitude higher than those of the A4 kernel. Removing the Park frame and OCRT (noPark) gives one-step errors of 0.134--0.149 and 256-step errors of 1.20--1.48.

\textbf{Material mismatch.} The training and test fields of the target material are kept fixed. Only the elastic constants of another material are used to build $A$, and all readout coefficients are refitted. When copper is the target and tungsten constants build the propagation operator, the one-step error rises to $2.20\times10^{-4}$ and the 256-step error rises to 0.183. When the roles are exchanged, the tungsten one-step error is $1.01\times10^{-4}$ and the 256-step error is 0.0223. Figure~\ref{fig:12}(b) shows that both mismatch directions increase the error by more than ten orders of magnitude compared with the matched material.

Taken together, the matched and mismatched cases illustrate how the same operator architecture can be reused across different single crystals. Cubic symmetry sets the kernel basis shared across materials, and the elastic constants set the propagation operator of each material. Even when the readout coefficients are refitted, the bias caused by a wrong propagation operator remains. For these five crystals, changing the material requires updating the propagation operator and re-estimating the readout coefficients; the network structure does not change.

On a single CPU thread, each material requires about 0.25 s per run, and all five materials take about 1.3 s. The timing includes data generation, readout fitting, and evaluation of the 256-step rollout prediction.

\section{Discussion}
\label{sec:disc}

\subsection{Representation Ability of the Restricted Neural Operator}
\label{sec:disc_representation}

The A4--Park neural operator separates the choice of structure from the identification of coefficients. Symmetry sets the available kernel basis. The geometry input sets how each basis term acts on the field. The samples set the weights of these basis terms. The same fit can therefore be explained in two ways. Looking along the generator directions shows the contributions of volumetric, deviatoric, and rotation-type coupling. Looking at the projection residual in the column space of the design matrix shows how well the given features and propagation depth cover the target increment.

The difference between cubic elasticity and loading history shows the value of a unified readout: different tasks can select different response components. In the cubic task, the 27 significantly nonzero slots are concentrated on the symmetric generators of one feature branch. The loading-history task is sensitive to the antisymmetric generator. The same slot definition lets these two responses be compared in one coordinate system.

This also explains the same-budget controls. In Table~\ref{tab:A2}, the A4 and random kernels have the same number of columns and the same rank, but their training residuals differ strongly. The direction of the column space relative to the target increment therefore matters. dense reallocates propagation depth, feature branch, and kernel degrees of freedom, and it changes both the rank and the condition number of the column space. With the same total number of parameters, the field increments that can be represented can still be very different.

G-FNO applies group-equivariant constraints to learnable convolutions inside Fourier layers \cite{ref42}. A4--Park fixes the algebraic basis of the linear equivariant kernel, gives task differences explicitly to the geometry input, and concentrates learning in the readout coefficients. The difference is where the symmetry constraint sits and what is identified.

\subsection{Limits of Applicability}
\label{sec:disc_limits}

\textbf{Material symmetry and kernel space.} The completeness of the four A4 generators is limited to linear A4-equivariant kernels on six-dimensional symmetric tensors. The approximation result for a fixed readout applies to the restricted class defined in Section~\ref{sec:op_readout}. The transversely isotropic and orthorhombic benchmarks do not belong to the A4 symmetry class used here. Figure~\ref{fig:10} shows that, even with a known frame, FNO still has lower errors on these two tasks. Setting $B$ to zero covers the cubic elasticity and uniform wave tasks tested here; the loading-history response needs this channel.

\textbf{Material orientation.} The Park frame handles common rotation of the field and the frame. Identifying an unknown orientation also needs response information. The measurement fractions reported in Section~\ref{sec:exp_equivariance} correspond to a setting where several samples share one orientation and the measurement points are included in the full-field error. Without measurements, the errors of the cube-trained model and FNO on the tilted test are about 46\% and 45\%. The amount of information needed for frame estimation should be understood together with the orientation relation between samples.

\textbf{Medium structure and prediction window.} For strongly layered media, the layer direction, interface position, and average stiffness must be provided as input; layer harmonics then represent interface coupling. The mode-by-mode correction identifies the diagonal coefficient of each mode separately, and its parameter count grows with the number of modes. Rollout error describes prediction performance within a given time window; Lyapunov stability is a separate theoretical question.

\textbf{Reference field and resolution.} The single-crystal results in Section~\ref{sec:app} measure the agreement of two-dimensional plane-strain predictions with the generating spectral solution under published elastic constants. Results for three-dimensional uniform and layered waves are reported in two separate settings. Table~\ref{tab:unified} evaluates the unified readout, while Section~\ref{sec:exp_3d} examines seq and FNO on different grids. For the independent finite-difference reference of wave2, a grid-refinement check on 3 seeds shows that, when $n$ goes from 80 to 160, the reference itself changes by $6\times10^{-5}$--$9\times10^{-5}$ for one step and $1.4\times10^{-2}$--$1.5\times10^{-2}$ for 256 steps. Both are larger than the differences of about $3\times10^{-6}$ and $6\times10^{-4}$ between A4 and the finer reference. The current resolution therefore supports reporting the difference between the model and this reference, but it is not enough to establish a strict upper bound on model error or to resolve absolute accuracy at the $10^{-15}$ level.

\textbf{Comparison scope.} The same-budget numerical comparison covers seq, the real-feature FNO, and DeepONet. The same-geometry comparison covers the A4, random, and dense kernels. G-FNO has not been included in a same-budget numerical comparison; conclusions about it are limited to architectural differences.

\subsection{Relation to Electrical Engineering}
\label{sec:disc_ee}

Three-phase electrical theory provides algebraic methods for extracting independent information from directional components and for choosing a rotating frame. Clarke projection gives in-plane orthogonal coordinates. Fortescue sequence decomposition gives a way to identify the zero-sequence component. The Park transform moves a field that changes with the frame into material coordinates. The three play different algebraic roles here.

On each face of the tetrahedron, the three projection directions sum to zero, so the zero sequence of the in-plane triplet is always zero. The two in-plane components kept on each face, together with the separately computed normal component, form the four-axis encoding. The A4 generators are set by the action of the tetrahedral group on the symmetric tensor space. OCRT makes the kernel in material coordinates transform consistently with the frame. The construction draws on three algebraic concepts from three-phase electrical theory: projection, sequence decomposition, and coordinate rotation. Specific models of motor magnetic circuits, inverter switching, and transmission lines are outside this construction.

This distinction suggests potential applications across different disciplines. Rotating frames in electric machines, component decomposition in power electronics and multiphase systems, and directional coupling in material and structural wave propagation all involve using known symmetry to constrain a field map. The transferable design principle is to first identify the couplings permitted by the physical system and then incorporate its specific propagation characteristics as model inputs.

\section{Conclusion}
\label{sec:concl}

The A4--Park neural operator writes material symmetry into the kernel, takes task geometry as an input, and organizes the coefficients to be identified across tasks with a unified readout. The four-axis tetrahedral encoding forms a tight frame on the deviatoric space. The four A4 generators completely represent linear equivariant kernels. The Park frame and OCRT keep the equivariance residual at machine precision when the field and frame rotate together. Once the geometry and features are given, learning reduces to closed-form least squares, and the representation error can be described by a projection residual.

The numerical results separate the role of the kernel basis from the role of propagation geometry. At the same parameter budget, seq has lower errors than FNO and DeepONet on cubic elasticity, loading history, one-dimensional waves, and two-dimensional waves. In the fixed-geometry two-dimensional wave control, the A4 kernel has lower errors than the random and dense kernels against both the generating spectral solution and the independent finite-difference reference. The layered example further shows that explicitly representing interface coupling can greatly reduce long-horizon rollout error.

The calculations for tungsten, aluminum, silicon, nickel, and copper give direct evidence of cross-material reuse. After the same 72-slot readout is fitted separately for each material, one-step and long-time predictions agree closely with the corresponding generating spectral solution. When the propagation operators of tungsten and copper are exchanged, the error rises by more than 10 orders of magnitude even after all coefficients are refitted. Thus, different materials share the coupling structure imposed by their common symmetry, whereas the propagation operator and readout coefficients must be updated for material-specific properties. By encoding symmetry in the kernel, propagation geometry in the input, and task-specific coefficients in the readout, the proposed framework provides an interpretable and parameter-efficient approach to symmetry-constrained operator learning.

\section*{CRediT authorship contribution statement}

\textbf{Wenpu Du}: Conceptualization, Methodology, Software, Validation, Formal analysis, Investigation, Data Curation, Visualization, Writing -- original draft, Project administration.

\textbf{Wenzheng Xu}: Conceptualization, Writing -- review \& editing.

\section*{Conflict of interest statement}
The authors declare no known competing financial interests or personal relationships that could have appeared to influence the work reported.

\section*{Data availability statement}
All data are generated by the procedures described in Sections~\ref{sec:op} and~\ref{sec:exp} and are independently reproducible: the cubic-elasticity, loading-history, and uniform and layered wave fields from the analytic and spectral constructions of Sections~\ref{sec:op_geometry} and~\ref{sec:exp_setup}, the independent finite-difference reference from the fourth-order scheme of Section~\ref{sec:exp_unified}, and the single-crystal reference fields from the exact Fourier--Galerkin propagator of Section~\ref{sec:app}. The generation and evaluation scripts accompany the code. The data and code will be made available by the authors upon reasonable request.

\section*{Code availability and reproducibility}
The A4--Park operator is implemented in Python. All key settings for reproducibility are provided: the data split (144 training and 60 test samples per seed), the seed groups (2701--2708 for the same-budget comparison and 1701--1708 for the unified readout), the evaluation convention (relative $L_2$ error, one-step labels, and 256-step rollout), the closed-form least-squares readout, and the task geometry inputs $E$, $D$, $A$ (Section~\ref{sec:op_geometry}). The codebase, including data generation, training and evaluation entry points, the four A4 generators, OCRT, and the \texttt{independent\_wave2.py} reference, will be made available by the authors upon reasonable request.

\appendix
\renewcommand{\thetable}{A\arabic{table}}
\setcounter{table}{0}

\section{Implementation and Parameter Protocol}
\label{sec:appendix_a}

Table~\ref{tab:A1} lists the input, quantities to be identified, parameter size, and solution method of each model. All training uses one-step labels; 256-step rollout is used only for evaluation.

\begin{table}[!htbp]
	\centering
	\caption{Implementation and parameter protocol.}
	\label{tab:A1}
	\footnotesize
	\begin{tabularx}{\textwidth}{@{}l >{\raggedright\arraybackslash\hsize=0.85\hsize}X >{\raggedright\arraybackslash\hsize=1.30\hsize}X l r >{\raggedright\arraybackslash\hsize=0.85\hsize}X@{}}
		\toprule
		Model & Input & Learnable quantity & Label use & Parameters & Solution \\
		\midrule
		seq & 6-channel field $+$ Park frame & $W$: $2\times36\times3\times4$ & One-step label & 864 & Adam 360 steps, batch 12, MSE \\
		\addlinespace
		FNO & 6-channel field & 22 real features $\times6\times6$ $+$ lift/out $6\times6$ & One-step label & 864 & Adam 360 steps, batch 12, MSE \\
		\addlinespace
		DeepONet & 25 sensors $\times6$ $+$ 21 trunk features & branch $25\times18$, trunk $21\times18$, out $6\times6$ & One-step label & 864 & Adam 360 steps, batch 12, MSE \\
		\addlinespace
		Unified A4 & $E$, $D$, $A$ $+$ $\phi_q$ $+$ Park & 72 slots: $9\times2\times4$ & One-step label & 72/task & Closed-form least squares \\
		\addlinespace
		Layered Unified & Same $+$ layer direction, interface, and average stiffness & 72 slots $+$ 8 layer harmonics & One-step label & 80/task & Closed-form least squares \\
		\addlinespace
		\makecell[l]{Mode-by-mode\\correction} & $E$, $D$, $A$ $+$ dispersion prior & One diagonal coefficient per mode & One-step label & $n_{\mathrm{modes}}$ & \makecell[l]{Mode-by-mode\\closed form} \\
		\bottomrule
	\end{tabularx}
\end{table}

Table~\ref{tab:A2} gives the design-matrix diagnostics for wave2 at seed 1701. The design matrices of A4 and random both have full column rank. The 72 parameters of dense span only a rank-48 column space, and the condition number is large. This control reflects the effect of reallocating parameters under a fixed budget.

\begin{table}[!htbp]
	\centering
	\caption{Design-matrix diagnostics (wave2, seed 1701).}
	\label{tab:A2}
	\footnotesize
	\setlength{\tabcolsep}{3pt}
	\resizebox{\textwidth}{!}{
	\begin{tabular}{@{}lrrrrrrrr@{}}
		\toprule
		Configuration & Structure & Parameters & Rank & $\sigma_{\min}/\sigma_{\max}$ & Condition number & Training residual & One-step & 256 steps \\
		\midrule
		A4 & $9\times2\times4$ & 72 & 72 & $4.38\times10^{-10}$ & $2.28\times10^{9}$ & $2.9\times10^{-15}$ & $1.19\times10^{-15}$ & $1.20\times10^{-12}$ \\
		random & $9\times2\times4$ & 72 & 72 & $2.20\times10^{-8}$ & $4.54\times10^{7}$ & $9.7\times10^{-2}$ & $1.53\times10^{-2}$ & 75.7 \\
		dense & $2\times1\times36$ & 72 & 48 & $2.92\times10^{-17}$ & $3.42\times10^{16}$ & $1.52\times10^{-4}$ & $2.38\times10^{-5}$ & $8.86\times10^{-3}$ \\
		\bottomrule
	\end{tabular}}
\end{table}

Table~\ref{tab:A3} uses the difference in relative $L_2$ error between seq and FNO under the same random seed as the paired difference, in percentage points. A negative value means seq has the lower error.

\begin{table}[!htbp]
	\centering
	\caption{Same-seed paired differences (8 seeds, 2701--2708).}
	\label{tab:A3}
	\small
	\setlength{\tabcolsep}{4pt}
	\resizebox{\textwidth}{!}{
	\begin{tabular}{@{}lrrrr@{}}
		\toprule
		Task & \makecell{Mean difference\\(percentage points)} & Standard deviation & Mean relative gain & seq wins \\
		\midrule
		cube & $-1.042$ & 0.172 & 46.6\% & 8/8 \\
		hist & $-11.861$ & 1.043 & 55.6\% & 8/8 \\
		wave1 & $-0.1206$ & 0.0110 & 69.5\% & 8/8 \\
		wave2 & $-0.0632$ & 0.0082 & 39.5\% & 8/8 \\
		\bottomrule
	\end{tabular}}
\end{table}

Table~\ref{tab:A4} gives the difference from the independent finite-difference reference after the readout is frozen. The reference uses $n=160$ and $dt=\mathrm{DT}/80$, with 2 samples per seed. For random, the lower limit of the 256-step error is 1.5 and the upper limit is $3.7\times10^{4}$. The grid-refinement result of the reference is given in Section~\ref{sec:disc_limits}.

\begin{table}[!htbp]
	\centering
	\caption{Independent finite-difference reference (wave2, 8 seeds, 16 samples; relative $L_2$ error, fraction).}
	\label{tab:A4}
	\begin{tabular}{@{}lrr@{}}
		\toprule
		Model & One-step & 256 steps \\
		\midrule
		A4 & $2.5$--$3.9\times10^{-6}$ & $5.5\times10^{-4}$--$6.9\times10^{-4}$ \\
		random & $1.4$--$1.8\times10^{-2}$ & $1.5$--$3.7\times10^{4}$ \\
		dense & $2.1$--$2.9\times10^{-5}$ & $7.5\times10^{-3}$--$1.05\times10^{-2}$ \\
		\bottomrule
	\end{tabular}
\end{table}

Table~\ref{tab:A5} lists the elastic constants before normalization. $C_{11}$, $C_{12}$, and $C_{44}$ are in GPa, and $A_Z$ is a dimensionless ratio. In the calculation, $C_{11}$ is normalized to 1.25, and $C_{12}/C_{11}$ and $C_{44}/C_{11}$ are kept unchanged.

\begin{table}[!htbp]
	\centering
	\caption{Elastic constants of five cubic single crystals (GPa).}
	\label{tab:A5}
	\begin{tabular}{@{}lrrrr@{}}
		\toprule
		Material & $C_{11}$ & $C_{12}$ & $C_{44}$ & $A_Z$ \\
		\midrule
		Tungsten & 523.0 & 203.0 & 160.0 & 1.00 \\
		Aluminum & 107.0 & 61.0 & 28.0 & 1.22 \\
		Silicon & 165.7 & 63.9 & 79.6 & 1.56 \\
		Nickel & 247.0 & 147.0 & 125.0 & 2.50 \\
		Copper & 168.0 & 121.0 & 75.4 & 3.21 \\
		\bottomrule
	\end{tabular}
\end{table}

\end{document}